\documentclass[letterpaper]{article}
\usepackage{aaai2027}
\usepackage[hyphens]{url}
\usepackage{graphicx}
\usepackage{natbib}
\usepackage{caption}
\usepackage{amsmath,amssymb,amsthm,mathtools}
\usepackage{booktabs}
\usepackage{algorithm}
\usepackage{algorithmic}
\usepackage{subcaption}

\newtheorem{proposition}{Proposition}
\newtheorem{theorem}{Theorem}
\newtheorem{lemma}{Lemma}
\newtheorem{corollary}{Corollary}

\renewcommand{\a}{\mathbf a}
\renewcommand{\b}{\mathbf b}
\newcommand{\bphi}{\boldsymbol \phi}
\newcommand{\bpsi}{\boldsymbol \psi}
\newcommand{\C}{\mathbf C}
\newcommand{\K}{\mathbf K}
\newcommand{\T}{\mathbf T}
\newcommand{\xvec}{\boldsymbol{x}}
\newcommand{\yvec}{\boldsymbol{y}}
\newcommand{\zvec}{\boldsymbol{z}}
\newcommand{\RR}{\mathbb R}
\newcommand{\OO}{\widetilde{O}}
\newcommand{\tK}{\widetilde{\mathbf K}}
\newcommand{\tC}{\widetilde{\mathbf{C}}}

\newcommand{\tT}{\widetilde{\mathbf T}}
\newcommand{\hK}{\widehat{\mathbf K}}
\newcommand{\KL}{\operatorname{KL}}
\newcommand{\uvec}{\mathbf u}
\newcommand{\vvec}{\mathbf v}
\newcommand{\eps}{\varepsilon}
\newcommand{\lam}{\lambda}

\title{The Missing Certificate: Sparse Sinkhorn for Semi-Relaxed Optimal Transport}
\author{
    Xiaxue Ouyang\textsuperscript{\rm 1}, 
    Xuan Jiang\textsuperscript{\rm 2}\protect\thanks{Joint first author.}, 
    Jiadi Lv\textsuperscript{\rm 1}, 
    Jingyi Zhang\textsuperscript{\rm 2,3}\corresponding, 
    Cheng Meng\textsuperscript{\rm 1}\corresponding
}
\affiliations{
    \textsuperscript{\rm 1}Center for Applied Statistics, Institute of Statistics and Big Data, Renmin University of China\\
    \textsuperscript{\rm 2}School of Mathematical Sciences, Beijing University of Posts and Telecommunications\\
    \textsuperscript{\rm 3}Key Laboratory of Mathematics and Information Networks (Beijing University of Posts and Telecommunications), Ministry of Education\\
    jyzhang2024@bupt.edu.cn, 
    chengmeng@ruc.edu.cn
}

\begin{document}
\maketitle

% Begin inlined from sections/abstract

\begin{abstract}
Semi-relaxed optimal transport (SROT) enforces one marginal exactly while relaxing the other, making it suitable for comparing measures with unequal reliability.
Although Sinkhorn iterations efficiently solve entropic SROT, each iteration requires dense Gibbs kernel actions with \textit{quadratic} time complexity.
Existing importance sparsification rules for OT do not directly extend to SROT: at the one-hard-marginal boundary, their sampling certificates degenerate to a trivial hard-marginal bound and lose the entrywise information required for effective kernel sampling.
We introduce \textsc{SparSROT}, an importance-sparsified Sinkhorn method based on a new computable upper bound for the unknown optimal SROT plan.
The resulting SROT-specific certificate combines both the distribution prior and local Gibbs geometry.
By constructing a sparse kernel with $s=\widetilde O(N)$ entries, \textsc{SparSROT} reduces the per-iteration cost from $O(N^2)$ to the \textit{near-linear} complexity $\widetilde O(N)$ with sample size $ N$.
Theoretically, we establish a high-probability guarantee showing that the sparse SROT value consistently approximates its dense counterpart.
Experiments on synthetic benchmarks, generative modeling, and computer vision applications show that \textsc{SparSROT} achieves accurate approximation and favorable runtime scaling while preserving the task-level gains of dense SROT.
\end{abstract}

\begin{links}
    \link{Code}{https://github.com/xiaxueouyang2001/SparSROT}
\end{links}

\section*{Introduction}
Optimal transport (OT) has become a central tool for comparing probability measures while respecting the geometry of the underlying space \citep{villani2009optimal,peyre2019computational}, with applications in statistics \citep{zhang2023optimal,lin2026seint}, computer vision \citep{wang2025gaussian}, machine learning \citep{frogner2015learning,arjovsky2017wasserstein}, natural language processing \citep{kang2026breaking,xue2026beyond}, and biomedical data analysis \citep{li2025double}. 
Beyond the classical balanced formulation, several variants have been developed to handle different forms of mismatch, including unbalanced OT (UOT, \citealt{chizat2018scaling,sejourne2019sinkhorn,pham2020unbalanced}), partial OT \citep{chapel2020partial}, robust OT \citep{le2021robust,shen2021accurate}, and Gromov-Wasserstein (GW) distances \citep{peyre2016gromov,solomon2016entropic}. 
In this work, we focus on semi-relaxed optimal transport (SROT), which enforces one trusted marginal exactly while allowing the other marginal to deviate from its prescribed distribution \citep{blondel2018smooth,le2021robust,fukunaga2022convergence}. 
This asymmetric relaxation is particularly useful when the two measures have unequal reliability. 
For instance, in robust OT barycenter estimation, the barycenter can be viewed as a clean latent template, whereas the observed input measures may contain noise, outliers, or local mass contamination \citep{nguyen2024barycenter,gazdieva2025robust}. 
SROT has also found applications in robust color transfer \citep{rabin2014adaptive,fukunaga2022block}, graph learning \citep{vincent2022semi}, and single-cell dynamics \citep{wang2026joint}.

OT and its variants remain computationally prohibitive for large-scale applications.
Entropic regularization alleviates this issue by turning the transport problem into Sinkhorn iterations, whose dominant operation repeatedly applies a Gibbs kernel \citep{cuturi2013sinkhorn}.
For dense Gibbs kernels, however, each iteration still requires a \textit{quadratic}-time kernel action, which is the main computational bottleneck and limits Sinkhorn scalability.
A number of Sinkhorn accelerations have been developed from different perspectives, including greedy and randomized coordinate/gradient descent updates \citep{genevay2016stochastic,altschuler2017near,dvurechensky2018computational,guo2020fast}, screening strategies \citep{alaya2019screening}, low-rank coupling factorization \citep{scetbon2021low,halmos2024low}, and parallelized OT implementations \citep{fatras2020learning,fatras2021unbalanced}. 
These methods can reduce the number of effective updates or improve practical efficiency, but they do not provide an efficient representation of the Gibbs kernel.
With $T$ Sinkhorn iterations, repeated dense kernel actions still incur $O(TN^2)$ cost in the dense case, where $N$ is the sample size.

A complementary line of work approximates the kernel itself, for example through Nystr\"om approximations \citep{altschuler2019massively}, positive feature maps \citep{scetbon2020linear}, or sparse kernel approximations \citep{schmitzer2019stabilized,gasteiger2021scalable,lisparsink,li2023efficient}.
Nystr\"om methods approximate the dense Gibbs kernel by a low-rank surrogate, while positive-feature methods design nonnegative low-dimensional feature representations of the kernel. 
Rather than imposing low-rank structure on the kernel, sparse approximation methods work directly with the original Gibbs kernel and preserve the prescribed geometry.
For a more detailed discussion, see \citet{ouyang2026sparsification}.
% Their effectiveness depends on whether the sparse representation retains the entries that contribute most to the transport value.

In particular, \citet{lisparsink} introduced \textsc{SparSink}, which treats kernel sparsification as a computational representation for entropic OT and UOT.
Its sampling rule favors entries that are more likely to contribute to the OT objective, leading to an effective sparse approximation of the Gibbs kernel. 
% The method derives computable upper bounds for the unknown optimal transport plan and uses them as importance weights to sample entries of the Gibbs kernel. 
We therefore examine whether this sampling strategy extends to SROT.
However, we show that a direct extension is ineffective.
At the one-hard-marginal limit, the UOT certificate collapses to the one-sided mass constraint and discards the entrywise information carried by the Gibbs kernel and the relaxed marginal.
To address this gap, we propose \textsc{SparSROT}, a sparse accelerated Sinkhorn method based on an SROT-specific certificate derived from the semi-relaxed optimality conditions.
The resulting sampling rule yields a sparse Gibbs kernel for semi-relaxed Sinkhorn iterations and recovers the balanced OT certificate in the hard-marginal limit.

\paragraph{Contributions.}
Our main contributions are summarized as follows.
\begin{itemize}
    \item We propose \textsc{SparSROT}, a sparse accelerated Sinkhorn method tailored to SROT.
    The method constructs a sparse sketch of the Gibbs kernel using a new computable, SROT-specific sampling certificate.
    In the hard-target-marginal limit, this certificate recovers the balanced OT case in \citet{lisparsink}.
    \item We establish the computational and theoretical guarantees of \textsc{SparSROT}.
    By sampling $s = \widetilde O(N)$ entries of the kernel, \textsc{SparSROT} reduces the per-iteration cost of semi-relaxed Sinkhorn from $O(N^2)$ to $\widetilde O(N)$.
    We further prove a high-probability SROT value guarantee showing that the sparse solution remains an accurate approximation of the original dense SROT objective, with approximation error vanishing as $N\to\infty$ under regularity conditions.
    \item We evaluate \textsc{SparSROT} on diverse synthetic benchmarks and real-world applications, demonstrating near-lossless approximation of dense SROT with more favorable runtime scaling.
    We further develop SROT-based modules for generative modeling and open-vocabulary multi-label classification, where SROT exhibits greater robustness to unreliable samples than balanced OT, while \textsc{SparSROT} preserves these task-level gains at substantially lower computational cost than dense SROT.
\end{itemize}

\paragraph{Notations.}
    We use uppercase bold letters for matrices, lowercase bold letters for vectors, and regular letters for scalars.
    Let $\Delta^{n-1}=\{\xvec\in\RR_+^n:\sum_{i=1}^n x_i=1\}$ be the $(n-1)$-dimensional simplex.
    We denote the all-ones vector by $\mathbf 1$.
    For a vector $\xvec$, $\|\xvec\|_p$ and $\|\xvec\|_\infty$ denote its $\ell_p$ and infinity norms, respectively.
    Denote $\operatorname{osc}(\xvec)=\max_i x_i-\min_i x_i$.
    For matrices of the same size, $\langle \mathbf A,\mathbf B\rangle=\sum_{i,j}A_{ij}B_{ij}$ denotes the Frobenius inner product.
    We use $\|\mathbf A\|_2$ for the spectral norm and $\operatorname{nnz}(\mathbf A)$ for the number of nonzero entries.
    The shifted generalized Kullback--Leibler divergence is defined by
    \begin{equation*}
        \KL(\mathbf A\|\mathbf B)=\sum_{i,j}\left(A_{ij}\log\frac{A_{ij}}{B_{ij}}-A_{ij}\right),
    \end{equation*}
    with the standard convention $0\log 0=0$.
    We use the same definition for vectors.
    For a coupling matrix $\T$, its entropy is $H(\T)=-\sum_{i,j}T_{ij}(\log T_{ij}-1)$.
    All elementwise operations are understood componentwise.
    In particular, $\odot$ and $\oslash$ denote elementwise multiplication and division, while $\log(\cdot)$ and $\exp(\cdot)$ are applied entrywise to vectors or matrices.
    We write $\OO(\cdot)$ for bounds up to polylogarithmic factors.
    
\section*{Background}
\label{sec:problem}
\subsection{Optimal Transport, UOT, and SROT}
Let $\a \in \Delta^{n-1}$ and $\b \in \Delta^{m-1}$ denote the source and target weights, and let $\C \in \mathbb{R}_+^{n \times m}$ be the cost matrix and $N=\max\{n,m\}$.
In this paper, we consider bounded ground costs between support points, with $0 \leq C_{ij} \leq c_0$ for some constant $c_0 > 0$.
Classical OT seeks a coupling between the two empirical probability measures by imposing two hard marginal constraints:
\begin{equation*}
     \min_{\T \geq 0;\T\mathbf 1 = \a, \T^\top\mathbf 1 = \b} 
    \langle \T, \C \rangle.
    % \quad\text{s.t.}\quad
    % \T\mathbf 1 = \a, 
    % \quad
    % \T^\top\mathbf 1 = \b.
\end{equation*}
To reduce the computational burden, \citet{cuturi2013sinkhorn} introduced an entropic regularization term to OT: 
\begin{equation*}
    \operatorname{OT}_\eps(\a,\b) = 
    \min_{\T \geq 0;\T\mathbf 1 = \a, \T^\top\mathbf 1 = \b} 
    \langle \T,\C\rangle - \eps H(\T).
    % \quad\text{s.t.}\quad
    % \T\mathbf 1 = \a , 
    % \quad
    % \T^\top\mathbf 1 = \b.
\end{equation*}
Defining the Gibbs kernel $\K\in\mathbb{R}_+^{n\times m}$ by
$K_{ij}=\exp(-C_{ij}/\eps)$, the entropic OT problem is equivalently written as the KL projection of $\K$ onto the transport polytope:
\begin{equation}
\label{eqn: entropic_OT}
    \operatorname{OT}_\eps(\a,\b;\K) = 
    \min_{\T \geq 0;\T\mathbf 1 = \a, \T^\top\mathbf 1 = \b}
    \eps\KL(\T \| \K).
    % \quad\text{s.t.}\quad
    % \T\mathbf 1 = \a, 
    % \quad
    % \T^\top\mathbf 1 = \b.
\end{equation}
Entropic SROT relaxes one side of this balanced formulation by keeping one marginal constraint hard while penalizing the other
\citep{le2021robust,fukunaga2022convergence}.
In this paper, we keep the source marginal fixed and penalize the target marginal as follows.
\begin{equation}
\label{eqn: SROT}
    \operatorname{SROT}_\eps(\a,\b;\K) = \min_{\T \ge 0;\T\mathbf{1} = \a}
    \eps \KL(\T \| \K)
    +\lam \KL(\T^\top \mathbf{1} \| \b),
\end{equation}
which allows the target marginal to deviate from the prescribed measure.
Entropic UOT further relaxes both marginal constraints through KL penalties
\citep{chizat2018scaling,pham2020unbalanced,sejourne2022faster}.
A standard entropic UOT formulation is
\begin{equation}
\label{eqn: UOT}
    \min_{\T\ge0}
    \eps \KL(\T \| \K)
    +\lambda_{\rm a}\KL(\T\mathbf 1 \| \a)
    +\lambda_{\rm b}\KL(\T^\top\mathbf 1 \| \b).
\end{equation}
The parameters $\lambda_{\rm a}$ and $\lambda_{\rm b}$ control the strengths of the source and target marginal penalties, respectively.
As both penalties tend to infinity, the soft marginal penalties enforce the two hard constraints, and UOT recovers balanced entropic OT.
In contrast, SROT arises as a one-sided limiting regime of UOT.
Taking $\lambda_{\rm a}\to\infty$ while fixing $\lambda_{\rm b}=\lambda$ enforces the source marginal constraint and recovers Equation~(\ref{eqn: SROT}).
% We write $\tau=\lam/\eps$ and denote the column marginal of the optimizer by $\mathbf r=\T^\top\mathbf 1$, with $r_j=\sum_iT_{ij}$.

Writing $\tau=\lam/\eps$, $\tau_{\rm a}=\lambda_{\rm a}/\eps$, and
$\tau_{\rm b}=\lambda_{\rm b}/\eps$, these entropic formulations admit a common matrix-scaling structure.
For UOT, the scaling vectors satisfy the unbalanced Sinkhorn updates
\begin{equation*}
    \mathbf u =
    \left(\a \oslash \K \mathbf v \right)^\frac{\tau_{\rm a}}{1+\tau_{\rm a}},
    \qquad
    \mathbf v =
    \left(\b \oslash \K^\top \mathbf u \right)^\frac{\tau_{\rm b}}{1+\tau_{\rm b}}.
\end{equation*}
The balanced and semi-relaxed cases are recovered as limiting regimes of these updates.
When $\tau_{\rm a}=\tau_{\rm b}\to\infty$, the exponents tend to one, and the updates reduce to standard entropic OT Sinkhorn iterations.
When $\tau_{\rm a}\to\infty$ and $\tau_{\rm b}=\tau$, the source update becomes a hard row normalization, yielding the semi-relaxed Sinkhorn iterations
\begin{equation*}
    \mathbf u = \a \oslash \K \mathbf v,
    \qquad
    \mathbf v =
    \left(\b \oslash \K^\top \mathbf u\right)^\frac{\tau}{1+\tau}.
\end{equation*}
After convergence, the transport plan takes the form
$\T = \operatorname{diag}(\mathbf u)\K\operatorname{diag}(\mathbf v)$,
and the corresponding objective values can be evaluated from this plan and the relevant marginal penalties.
For dense kernels, matrix-vector products with $\K$ and $\K^\top$ dominate each Sinkhorn iteration, yielding \textit{quadratic} per-iteration cost rather than the \textit{cubic} cost of generic OT solvers.

\subsection{Motivation}
We consider constructing a sparse sketch $\tK$ that approximates the original dense Gibbs kernel $\K$.
The overall transport cost gives $ \langle \T, \C \rangle = \sum_{i,j} T_{ij} C_{ij}$, suggesting that entries carrying larger transport mass should receive higher sampling priority.
Because $\T=\operatorname{diag}(\mathbf u)\K\operatorname{diag}(\mathbf v)$, the transport plan $\T$ shares the sparsity pattern of $\K$.
Sparsifying $\K$ can therefore be interpreted as selecting terms from this summation, which motivates an importance sampling view of kernel sparsification.
For estimating this OT objective, the ideal kernel sampling probabilities are proportional to $T_{ij}C_{ij}$.

When ground costs are bounded, the main obstacle is that these ideal sampling weights depend on the unknown transport plan.
\citet{lisparsink} addressed this issue through \textsc{SparSink}, which derives computable upper bounds for $\T$ from the Sinkhorn structure.
For balanced OT, the two hard marginals imply $T_{ij}\le \sqrt{a_i b_j}$, leading to the sampling weight $p_{ij}\propto \sqrt{a_i b_j}$.
For UOT, the Sinkhorn equations still expose both marginals, but through softened scaling rather than exact projection.
Specifically,
\begin{equation*}
    \left(u_i\right)^\frac{1+\tau_{\rm a}}{\tau_{\rm a}} K_{ij} v_j \leq a_i,
    \qquad
    u_i K_{ij} \left(v_j\right)^\frac{1+\tau_{\rm b}}{\tau_{\rm b}} \leq b_j,
\end{equation*}
These inequalities yield the UOT plan upper bound
\begin{equation*}
    T_{ij} \le
    a_i^\frac{\tau_{\rm a}}{\tau_{\rm a} + \tau_{\rm b} + 1}
    K_{ij}^\frac{1}{\tau_{\rm a} + \tau_{\rm b} + 1}
    b_j^\frac{\tau_{\rm b}}{\tau_{\rm a} + \tau_{\rm b} + 1}.
\end{equation*}
Therefore, the corresponding UOT sampling weight can be chosen as
\begin{equation*}
    p_{ij} \propto
    a_i^\frac{\tau_{\rm a}}{1 + \tau_{\rm a} + \tau_{\rm b}}
    K_{ij}^\frac{1}{1 + \tau_{\rm a} + \tau_{\rm b}}
    b_j^\frac{\tau_{\rm b}}{1 + \tau_{\rm a} + \tau_{\rm b}}.
\end{equation*}
When both penalties grow at the same rate, the exponent of $K_{ij}$ vanishes and the two marginal exponents both approach $1/2$.
Then, the UOT weight recovers the balanced OT weight $\sqrt{a_i b_j}$.

At the SROT boundary, however, $\tau_{\rm a}\to\infty$ while $\tau_{\rm b}=\tau$ remains finite.
In this one-sided limit, the exponents of $K_{ij}$ and $b_j$ vanish, and the inherited certificate degenerates to $ T_{ij} \le a_i$.
Although this bound records row feasibility, it removes the local kernel value and target prior that rank entries within a hard source row.
The inherited \textsc{SparSink} certificate therefore no longer provides an effective entrywise sampling rule for SROT.
This motivates the SROT-specific certificate developed next.

\section*{Method}
\label{sec:method}
\begin{figure*}[t]
    \centering
    \begin{subfigure}[c]{0.25\textwidth}
        \centering
        \includegraphics[width=\linewidth]{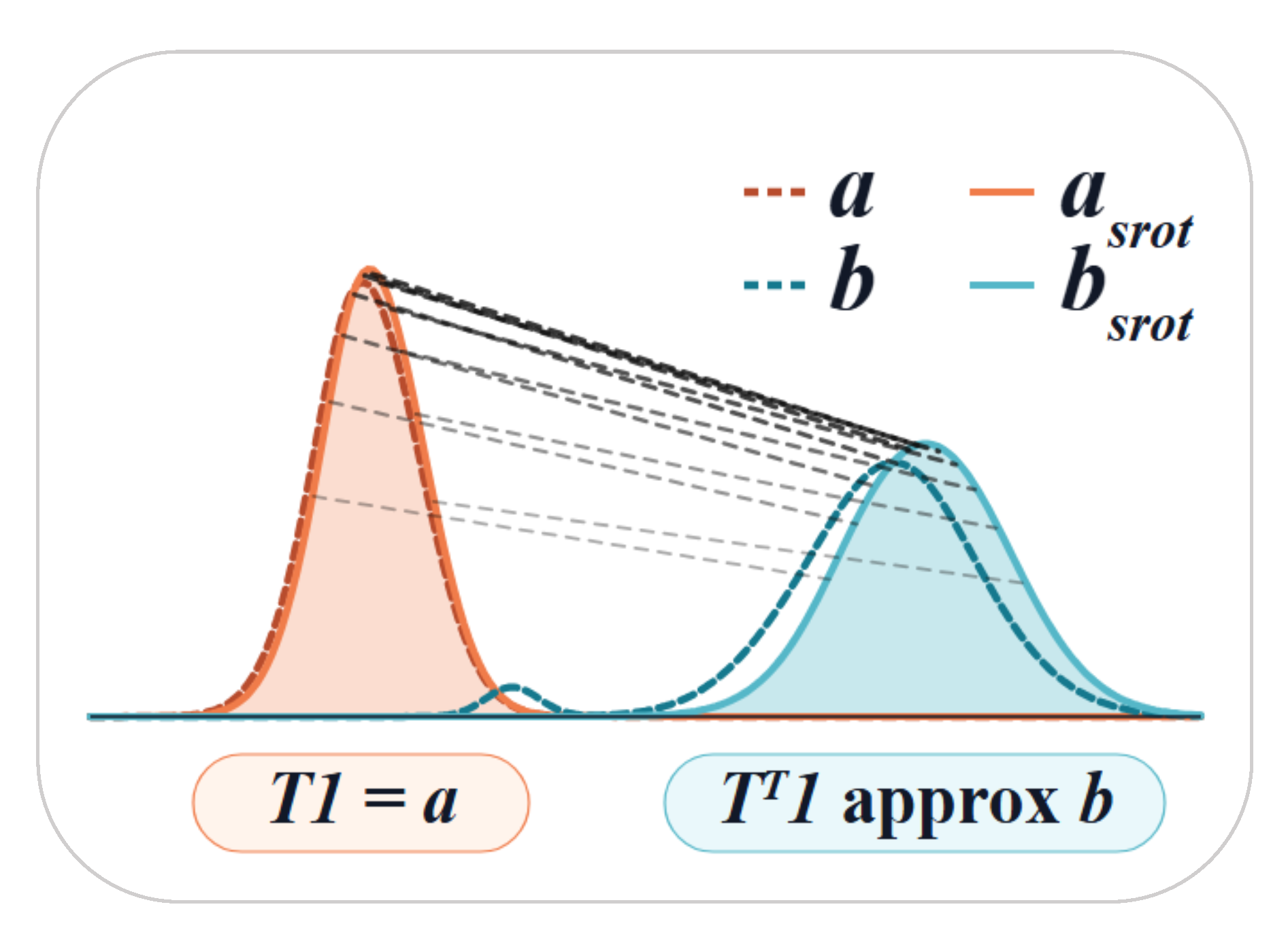}
        \caption{SROT marginal relaxation.}
        \label{fig:srot-relaxation}
    \end{subfigure}
    \hspace{0\textwidth}
    \begin{subfigure}[c]{0.7\textwidth}
        \centering
        \includegraphics[width=\linewidth]{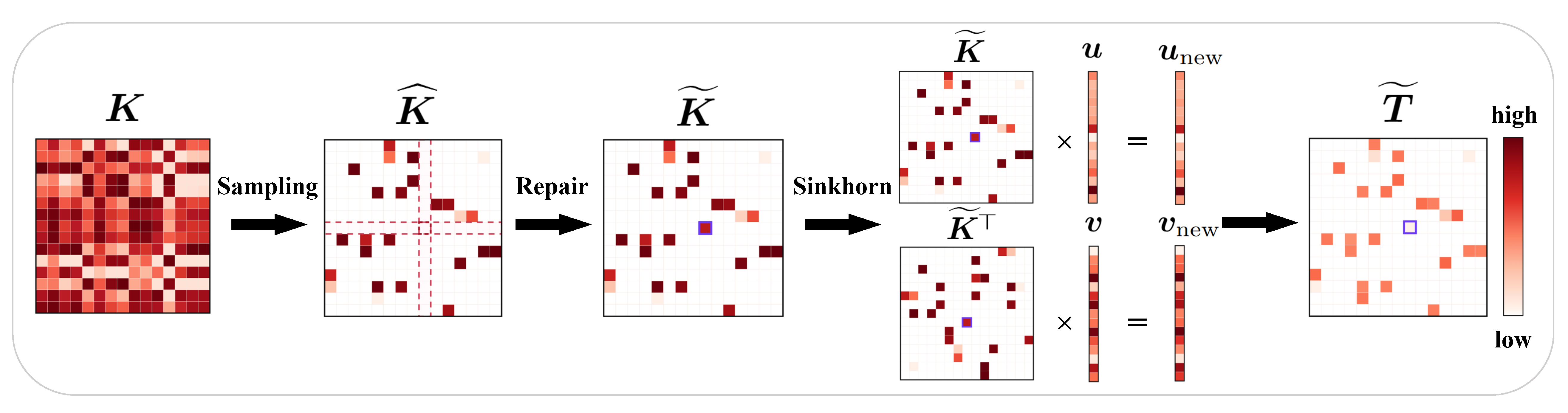}
        \caption{Sparse kernel construction and sparse semi-relaxed Sinkhorn.}
        \label{fig:sparse-kernel}
    \end{subfigure}
    \caption{Overview of \textsc{SparSROT}.
    (a) SROT enforces one marginal and penalizes deviations of the other.
    (b) \textsc{SparSROT} uses SROT-specific importance probabilities to sample and rescale the dense Gibbs kernel $\K$, forming $\hK$.
    It repairs empty rows and columns to obtain a valid surrogate $\tK$, and then performs sparse semi-relaxed Sinkhorn updates to compute the sparse coupling.
    The repaired entries are outlined in purple.
    Color intensity denotes entry magnitude.}
    \label{fig:framework}
\end{figure*}

In this section, we develop \textsc{SparSROT}, an importance sparsification method for SROT.
Figure~\ref{fig:framework} summarizes the overall workflow.
We first derive an SROT-specific certificate from the semi-relaxed optimality equations and use it to construct the sampling rule.
We then build a sparse sketch $\tK$ of $\K$, run semi-relaxed Sinkhorn with sparse kernel actions, and analyze the resulting computational and theoretical guarantees.

\subsection{SROT Certificate}
Importance sampling suggests that the sampling weights should be tied to the entries of the unknown optimal plan.
However, as shown in Section~\ref{sec:problem}, the inherited UOT certificate loses this entrywise information at the one-hard-marginal boundary.
Here, we return to the SROT \textit{optimality equations} and derive a new natural upper bound for the transport plan.
Let $\T$ solve Equation~(\ref{eqn: SROT}), and write $\mathbf r=\T^\top\mathbf 1$.
The row-constrained first-order condition of Equation~(\ref{eqn: SROT}), together with $\sum_j T_{ij} = a_i$, gives
\begin{equation*}
    T_{ij}
    =
    \frac{a_iK_{ij} (b_j/r_j)^\tau}
    {\sum_l K_{il} (b_l/r_l)^\tau},
\end{equation*}
% This fixed point has the desired structure for sparsification.
% The factor $K_{ij}$ ranks entries by the local kernel value, while $(b_j/r_j)^\tau$ records the soft target feedback.
which still contains the unknown column marginal $\mathbf r$.
The following proposition removes this dependence and bounds $T_{ij}$ using only $\a$, $\b$, $\K$, and $\tau$.
\begin{proposition}[SROT certificate]
\label{prop:srot-certificate}
Let $\T$ solve Equation~(\ref{eqn: SROT}).
Define
\begin{equation}
\label{eqn: compute_B}
    B_{ij} =
    \frac{ \left( a_i K_{ij} \right)^{1/ (1 + \tau)}
    b_j^{\tau/ (1 + \tau)} }
    {\sum_l K_{il}^{1/ (1 + \tau)} b_l^{\tau/ (1 + \tau)}}.
\end{equation}
Then $T_{ij}\le B_{ij}$ for all $i,j$.
\end{proposition}

It uses $T_{ij}\le r_j$ to remove the unknown column marginal and then lower bounds the row denominator over the simplex.
Because $B_{ij}$ is fully computable before solving SROT, it can guide sampling directly.
Compared with the inherited boundary bound $T_{ij}\le a_i$, this certificate also retains the local Gibbs geometry $K_{ij}$ and the target prior $b_j$.
We use this computable upper envelope to construct the sampling weight.

% The certificate has two informative limiting regimes.
% As $\tau\to0$, $B_{ij}$ reduces to the row-normalized Gibbs mass $a_iK_{ij}/\sum_lK_{il}$.
% As $\tau\to\infty$, $B_{ij}$ approaches $b_j$, while the balanced OT limit calls for the sampling weight $\sqrt{a_ib_j}$.
% These endpoint behaviors guide the construction of the SROT sampling rule.
The importance-sampling sparsification strategy for $\K$ suggests that the desired sampling probability $p_{ij}$ is proportional to $T_{ij}C_{ij}$.
Since the cost $C_{ij}$ is uniformly bounded, this reduces to $p_{ij} \propto T_{ij}$.
Proposition~\ref{prop:srot-certificate} gives $T_{ij}\le B_{ij}$, while the hard row marginal gives $T_{ij}\le a_i$.
We combine these two valid upper bounds through a geometric interpolation whose exponent connects the zero target-penalty regime ($\lam \to 0$) with the balanced OT limit ($\lam \to \infty$).
\begin{proposition}
\label{prop:srot-weight}
    Let $\T$ solve Equation~(\ref{eqn: SROT}), and let $B_{ij}$ be defined in Proposition~\ref{prop:srot-certificate}.
    Set $\alpha(\tau)=\tau/(1+2\tau)$.
    Then the sampling weight
    \begin{equation}
    \label{eqn: compute_weight}
        w^{\mathrm{srot}}_{ij}
        =
        a_i^{\alpha(\tau)}B_{ij}^{1-\alpha(\tau)}
    \end{equation}
    is an upper bound on $T_{ij}$. 
    As $\tau\to0$, $w^{\mathrm{srot}}_{ij}$ reduces to $a_iK_{ij}/\sum_lK_{il}$.
    As $\tau\to\infty$, $w^{\mathrm{srot}}_{ij}$ recovers the balanced OT sampling weight $\sqrt{a_i b_j}$ in \textsc{SparSink}.
\end{proposition}

Proposition~\ref{prop:srot-weight} formalizes the sampling weight used by \textsc{SparSROT}.
We obtain the corresponding sampling probability by normalization:
\begin{equation}
\label{eqn: compute_prob}
    p_{ij} =
    \frac{w^{\mathrm{srot}}_{ij}}{\sum_{r,l}w^{\mathrm{srot}}_{rl}}.
\end{equation}

\subsection{Algorithm}
\textsc{SparSROT} constructs a sparse kernel from $w^{\mathrm{srot}}_{ij}$ using a Poisson sampling scheme.
Denote $N = \max\{n,m\}$.
Given an expected support size $N < s < nm$, each entry of $\K$ is sampled independently with probability
$p_{ij}^\ast = \min\{1,(s-N)p_{ij}\}$.
The sparse kernel is defined by
\begin{equation}
\label{eqn: sample_K}
    \widehat K_{ij} =
    \begin{cases}
    K_{ij}/p_{ij}^\ast, & \text{with prob. } p_{ij}^\ast =\min\{1,(s-N)p_{ij}\},\\
    0, & \text{otherwise}.
\end{cases}
\end{equation}
The inverse-probability factor $1/p_{ij}^\ast$ ensures that $\mathbb{E}\{\widehat K_{ij}\}=K_{ij}$.
The expected support size satisfies $\mathbb{E}\{\operatorname{nnz}(\hK)\}=\sum_{i,j}p_{ij}^\ast\leq(s-N)\sum_{i,j}p_{ij}=s-N$.
Thus, the sketch $\hK$ is entrywise unbiased and has expected support at most $s-N$.
Before running semi-relaxed Sinkhorn, we apply the \textsc{Repair} algorithm to each empty row or column of $\hK$.
This step guarantees that every source row and target column contains at least one positive entry, ensuring that all sparse kernel actions are well-defined.
The repair adds at most $\max\{|\mathcal S_r|,|\mathcal S_c|\}\leq N$ entries, and hence the repaired sketch satisfies $\mathbb{E}\{\operatorname{nnz}(\tK)\}\leq s$.
Algorithm~\ref{alg:sparsrot} summarizes the complete sparse solver.
\textsc{Repair} algorithm provided in Appendix~\ref{app:additional-experiments} details the repair procedure.

% 前面得补一个f_SROT的定义
\begin{algorithm}[t]
\caption{\textsc{SparSROT}}
\label{alg:sparsrot}
\begin{algorithmic}[1]
    \STATE \textbf{Input:} $\a \in \Delta^{n-1}, \b \in \Delta^{m-1}; \C,\K \in \RR_+^{n \times m}$; $N<s<nm$, $\eps, \lam, \delta > 0$
    \STATE Compute $\{p_{ij}\}$ by Equations~(\ref{eqn: compute_B}),~(\ref{eqn: compute_weight}) and~(\ref{eqn: compute_prob})
    \STATE Construct $\hK$ with $\{p_{ij}\}$ according to~(\ref{eqn: sample_K})
    \STATE Repair $\tK=$ \textsc{Repair}$(\K,
    \hK)$
    \STATE Compute $\tC = -\eps\log \tK$
    \STATE \textbf{Initialize:} $t\gets0$; $\bphi^{(0)}\gets \mathbf 0$,
    $\bpsi^{(0)}\gets \mathbf 0$
    \REPEAT
    \STATE $t \gets t+1$
    \STATE $\bphi^{(t)} \gets \eps
    \left[\log\a - \log\left( \tK e^{\bpsi^{(t-1)}/\eps} \right)\right]$
    \STATE $\bpsi^{(t)} \gets \frac{\lam\eps}{\lam+\eps}
    \left[ \log\b - \log\left( \tK^\top e^{\bphi^{(t)}/\eps} \right)\right]$
    \UNTIL $\|\bphi^{(t)}-\bphi^{(t-1)}\|_1+\|\bpsi^{(t)}-\bpsi^{(t-1)}\|_1\le\delta$
    \STATE Compute $\tT = \operatorname{diag}(e^{\bphi^{(t)}/\eps})\tK\operatorname{diag}(e^{\bpsi^{(t-1)}/\eps})$
    \STATE \textbf{Output:} $\langle \tT, \tC \rangle + \lam\KL(\tT^\top\mathbf{1} \| \b)- \eps H(\tT) $
    % \STATE \textbf{Output:}
    % $f_{\rm srot}(\bphi^{(t)},\bpsi^{(t)};\tK)$ according to (\ref{eqn: srot_dual})
\end{algorithmic}
\end{algorithm}

\paragraph{Computational cost.}
Let $T$ be the number of Sinkhorn iterations and $N=\max\{n,m\}$.
A standard dense SROT implementation stores the full kernel $\K$ and applies matrix-vector products with $\K$ and $\K^\top$ per iteration, requiring $O(N^2)$ memory and $O(TN^2)$ time.
\textsc{SparSROT} first constructs a sparse sketch $\hK$ with sampling budget $s-N$, which costs $O(N^2)$ time and can be parallelized.
The \textsc{Repair} step adds only $O(N)$ work.
After the sketch is formed, each Sinkhorn iteration uses sparse matrix-vector products with $O(s)$ work and $O(s+N)$ memory.
The final reported value computation requires $O(s)$ time.
Thus, the total cost of Algorithm~\ref{alg:sparsrot} is $O(N^2+Ts)$.
Under the sampling schedule $s=\widetilde O (N)$, this becomes $\widetilde O(N^2 + TN)$.
\textsc{SparSROT} follows the same computational model as \textsc{SparSink}: it accelerates repeated Sinkhorn iterations, while the construction cost is noly incurred once per solve and amortized over the subsequent iterations.
% while pairwise costs may be precomputed, streamed once, or supplied by an existing kernel routine.
% The $O(N^2)$ construction cost is incurred once per solve and amortized over the subsequent iterations.

\subsection{Theoretical Guarantee}
\label{sec:theory}
We establish a scalar SROT value guarantee for \textsc{SparSROT} that parallels the consistency result for \textsc{SparSink}.
Under mild regularity conditions, the sparse dual solution approximately optimizes the dense SROT objective with high probability, and its error vanishes as $N \to \infty$.
All proofs are deferred to Appendix~\ref{app:theory-proofs}.

Let $s$ denote the expected support size of $\tK$, and let $b_s=s-N$ denote the sampling budget.
By construction, the repaired sparse kernel $\tK$ has no empty rows or columns.
% The entropic SROT dual of Equation~(\ref{eqn: SROT}) is
% \begin{equation*}
% \begin{aligned}
%     &\operatorname{SROT}(\a,\b;\T) \\&=
%     \min_{\T \ge 0;\T\mathbf{1} = \a}
%     \langle \T, \C \rangle 
%     +\lam \KL(\T^\top \mathbf{1} \| \b)
%     - \eps H(\T).
% \end{aligned}
% \end{equation*}
% Let $\T^\ast$ and $\tT$ denote the optimal plans of the dense and sparse SROT problems
% $\operatorname{SROT}(\a,\b;\K)$ and $\operatorname{SROT}(\a,\b;\tK)$, respectively.
% where 
% \begin{equation}
% \label{eqn: srot_dual}
% \begin{aligned}
%     f_{\rm srot}(\bphi, \bpsi;\K)
%     &:=
%     \a^\top \bphi+\lam\b^\top\mathbf 1
%     -\lambda \b^\top \exp(-\bpsi/\lambda)\\
%     &\quad
%     -\eps \exp(\bphi/\eps)^\top\K \exp(\bpsi/\eps).
% \end{aligned}
% \end{equation}
% Let $(\bphi^\ast,\bpsi^\ast)$ maximize the dense SROT dual problem $f_{\rm srot}(\cdot, \cdot;\K)$,
% and let $(\widetilde{\bphi},\widetilde{\bpsi})$ maximize the sparse dual problem $f_{\rm srot}(\cdot, \cdot;\tK)$.

\begin{theorem}
\label{thm:sparsrot-stability}
    Under the following regularity conditions:
    (i) $K_{ij}\in[k_{\min},1]$ for all $i,j$ with some constant $ k_{\min} > 0$; 
    (ii) $p_{ij} \ge c_3 / N^2$ for $0< c_3 \leq 1$;
    (iii) $b_s \geq c_4 N\log^4 (2N)$, where $c_4 = 8/ \left(c_3\log^4(1+\eta)\right)$ and $\eta > 0$; and
    (iv) $\operatorname{osc}(\log\a)=O(1), \operatorname{osc}(\log\b)=O(1)$.
    Then, with probability tending to one,
    \begin{equation*}
    \label{eq:sparsrot-value-stability}
        \left|\operatorname{SROT}_\eps(\a,\b;\tK) - \operatorname{SROT}_\eps(\a,\b;\K)\right|
        \le
        C\eps \sqrt{N/b_s},
    \end{equation*}
    % \begin{equation}
    % \label{eq:sparsrot-value-stability}
    %     \left|
    %     f_{\rm srot}(\bphi^\ast,\bpsi^\ast;\K)
    %     -
    %     f_{\rm srot}(\widetilde{\bphi},\widetilde{\bpsi};\K)
    %     \right|
    %     \le
    %     C\eps
    %     \sqrt{N/b_s},
    % \end{equation}
    where $C$ is a constant independent of $N$.
    % In particular,
    % \begin{equation*}
    %     f_{\rm srot}(\widetilde{\bphi},\widetilde{\bpsi};\K)
    %     \le
    %     f_{\rm srot}(\bphi^\ast,\bpsi^\ast;\K)
    %     +
    %     C\eps\sqrt{N/b_s}.
    % \end{equation*}
\end{theorem}

We now discuss the regularity conditions in Theorem~\ref{thm:sparsrot-stability}.
Condition (i) follows from the bounded-cost assumption $C_{ij} \leq c_0$.
Condition (ii) can be enforced by mixing the importance distribution with a small uniform component, a standard shrinkage strategy in subsampling \citep{ma2014statistical,yu2022optimal,lisparsink}.
Condition (iii) specifies the sampling budget and leads to the nearly linear support regime $s=\widetilde O(N)$.
Condition (iv) excludes highly spiky probability vectors $\a$ and $\b$.
Under these assumptions, Theorem~\ref{thm:sparsrot-stability} provides a high-probability scalar value guarantee, although the algorithm applies more broadly in practice.

The following result characterizes the convergence rate and total computational complexity of Algorithm~\ref{alg:sparsrot}.

\begin{theorem}[Computational complexity of \textsc{SparSROT}]
\label{thm: L_complexity}
    The number of Sinkhorn iterations in Algorithm~\ref{alg:sparsrot} satisfies
    \begin{equation}
    \label{eqn: L_order}
        T \leq 2 + \frac{ \log\left(N(1+\beta)\|\bpsi^{(1)}\|_\infty/\delta\right)}
        {\log\left(1/\beta\right)}.
    \end{equation}
    where $\beta=\lam / (\lam+\eps)$.
    Under the same conditions as Theorem~\ref{thm:sparsrot-stability},
    % Assume $K_{ij} \in [k_{\min},1]$ for all $i,j$, and $p_{ij}\ge c_3/N^2$ for $0 < c_3 \leq 1$.
    % Further suppose $\operatorname{osc}(\log\a)=O(1), \operatorname{osc}(\log\b)=O(1)$, and fixed $\lam, \eps$ as constants.
    % When $b_s \geq c_4 N\log^4(N)$ for some constant $c_4>0$, 
    % it becomes
    % \begin{equation*}
    %     T = O \left( \log \left(\frac{N\log N}{\delta}\right)\right).
    % \end{equation*}
    if $\operatorname{nnz}(\tK)=O(s)$, the total computational cost of Algorithm~\ref{alg:sparsrot} is
    \begin{equation*}
        O \left(N^2 + s \log \left(\frac{N\log N}{\delta}\right)\right),
    \end{equation*}
    with fixed $\lam$ and $\eps$.
\end{theorem}

% \begin{corollary}[Computational complexity of \textsc{SparSROT}]
% \label{coro: complexity}
%     Under the same settings in Theorem~\ref{thm: L_complexity}, if $\operatorname{nnz}(\tK)=O(s)$, the total computational cost of Algorithm~\ref{alg:sparsrot} is
%     \begin{equation*}
%         O \left(N^2 + s \log \left(\frac{N\log N}{\delta}\right)\right).
%     \end{equation*}
% \end{corollary}

\section*{Experiments}
% SROT是否更适合颜色迁移？
We evaluate \textsc{SparSROT} in three settings.
(1) Synthetic experiments measure scalar SROT approximation under matched support budgets.
(2) Runtime experiments assess the scalability of the CSR-based sparse-kernel solver as the problem size grows.
(3) Application experiments examine whether \textsc{SparSROT} preserves the task-level gains of dense SROT relative to balanced OT in generative modeling and open-vocabulary multi-label classification.
Appendix~\ref{app:additional-experiments} provides implementation details and additional results, including color transfer experiments that assess transport-plan fidelity.

All experiments are implemented on a server with 256 GB of RAM, one 64-core Intel(R) Xeon(R) Gold 5218 CPU, and four GeForce RTX 3090 GPUs.

\subsection{Synthetic Approximation}
% 可以考虑Wasserstein-Fisher-Rao distance
\paragraph{Experimental settings.}
We compare the methods using the empirical relative mean absolute error (RMAE) over 50 replications,
\begin{equation*}
    \operatorname{RMAE}
    =
    \frac{1}{50} \sum_{i=1}^{50}
    \frac{|\widetilde F_{\rm{srot}}^{(i)} - F_{\rm{srot}}^{(i)}|}
    {F_{\rm{srot}}^{(i)}},
\end{equation*}
where $F_{\rm{srot}}=\langle \T, \C \rangle + \lam\KL(\T^\top\mathbf{1}\|\b )$, $F_{\rm{srot}}^{(i)}$ is computed by the classical Sinkhorn algorithm in replication $i$, and $\widetilde F_{\rm{srot}}^{(i)}$ is the corresponding estimate from each method.
We use synthetic settings $C1$ and $C2$ (Appendix~\ref{app:additional-experiments}).
The source and target supports $\xvec_i$ and $\yvec_j$ are sampled independently.
We use squared Euclidean costs $C_{ij}=\|\xvec_i-\yvec_j\|_2^2$, \(N=n=m=1000\), \(d\in\{5,10,20,50\}\), \(\eps\in\{10^{-1},10^{-2}\}\), and \(\lam=1\).
We set the expected support size to $s \in \{2,2^2,2^3,2^4\}s_0(N)$, where $s_0(N) = 10^{-3}N\log^4N$ is chosen according to Theorem~\ref{thm:sparsrot-stability}.

\paragraph{Baselines and results.}
We compare \textsc{SparSROT} with four baselines.
\texttt{RandSROT} follows \textsc{SparSROT} but samples entries of $\K$ uniformly.
\texttt{NysSROT} approximates the kernel matrix with a Nystr\"{o}m low-rank surrogate \citep{altschuler2019massively}.
\texttt{FeatSROT} provides a low-rank kernel approximation using low-dimensional positive feature maps \citep{scetbon2020linear}.
\texttt{TruncSROT} retains only the largest entries of $\K$ and sets the rest to zero
\citep{schmitzer2019stabilized}.
% \texttt{SparSink-OT} uses the direct sampling weight $p_{ij} \propto \sqrt{a_ib_j}$ as in \textsc{SparSink} OT case \citep{lisparsink}.
% \texttt{Boundary-SROT} considers the $\tau \to 0$ boundary case, i.e., $p_{ij} \propto a_iK_{ij}/\sum_lK_{il}$.
% The last two baselines isolate the two boundary cases that motivate Proposition~\ref{prop:srot-weight}.
All methods use the same $\eps$, $\lam$, expected support size $s$, stopping tolerance $\delta$, and maximum iteration rule.
We select $r = \lceil s/N \rceil$ columns of $\K$ for \texttt{NysSROT} and \texttt{FeatSROT}, so that all baselines use comparable computational budgets.

\begin{figure*}[!t]
\centering
\includegraphics[width=0.9\textwidth]{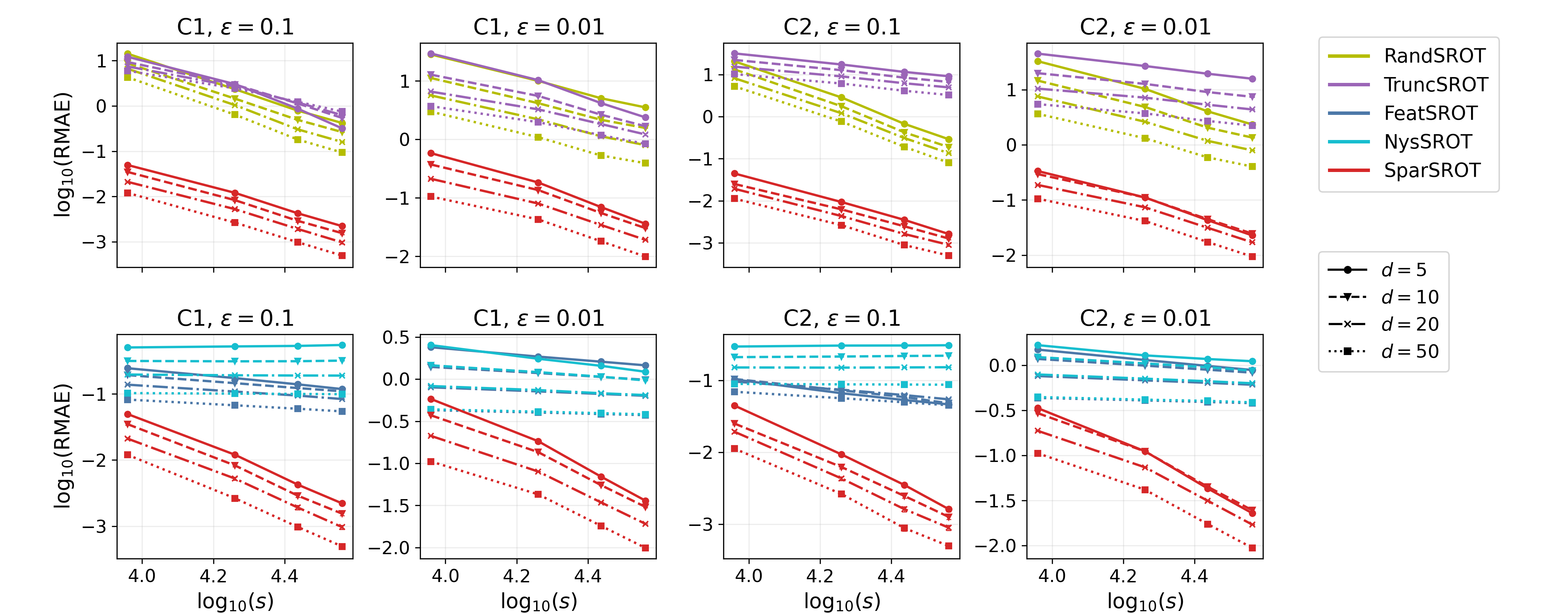}
\caption{RMAE of the kernel approximation methods as the sparse support budget \(s\) increases.
The top row compares \textsc{SparSROT} with \texttt{RandSROT} and \texttt{NysSROT}, while the bottom row compares \textsc{SparSROT} with \texttt{FeatSROT} and \texttt{TruncSROT}.
All methods are evaluated under matched computational budgets $s$.
Columns correspond to combinations of data mechanisms \(C1\) and \(C2\) and regularization levels \(\eps\in\{0.1,0.01\}\).}
\label{fig:RMAE}
\end{figure*}

Figure~\ref{fig:RMAE} shows that \textsc{SparSROT} consistently achieves the smallest approximation error across all settings.
The improvement over \texttt{RandSROT} and \texttt{TruncSROT} demonstrates the benefit of SROT-specific importance sampling over uniform sampling and truncation.
Compared with the low-rank surrogates \texttt{NysSROT} and \texttt{FeatSROT}, \textsc{SparSROT} is also more accurate under the same computational budget, especially when low-rank approximation is less effective, for example, when the Gibbs kernel becomes highly concentrated; see Appendix~\ref{app:additional-experiments} for additional smaller-\(\eps\) results.
These results suggest that the proposed sparsification strategy preserves the scalar SROT objective more faithfully than competing kernel-approximation baselines.

% This pattern supports the role of the endpoint-compatible certificate.
% The two SROT-specific baselines are useful in some local or low-budget panels, but the combined certificate gives the lowest average scalar cost error.
% The gap to \texttt{NysSROT} should be read within this storage-matched protocol, where local independent-support regimes remain difficult for a low-rank kernel surrogate.

\subsection{Runtime Analysis}
\begin{figure}[htbp]
\centering
\includegraphics[width=0.8\columnwidth]{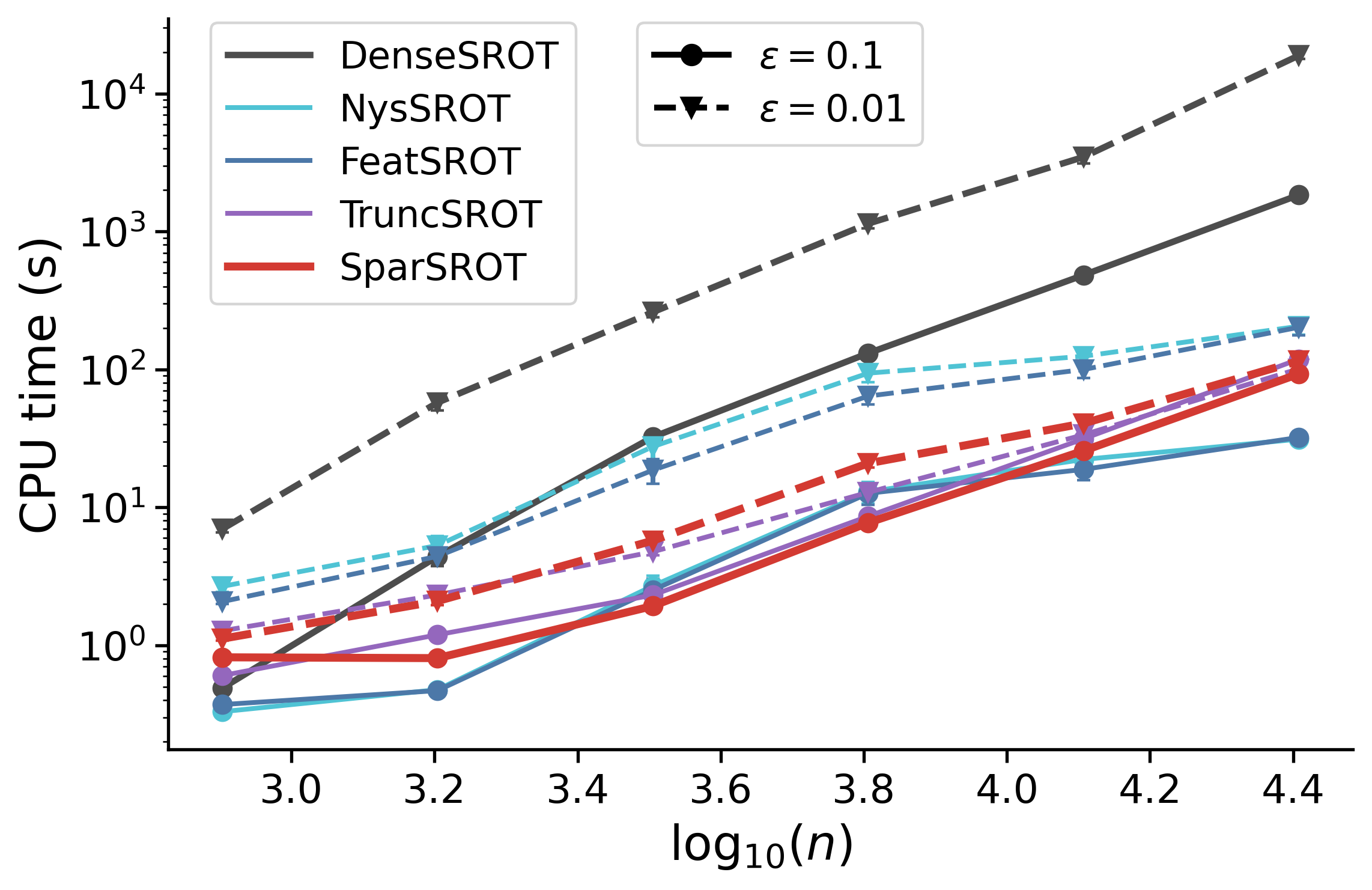}
\caption{CPU runtime (s) as sample size $n \in 100 \times \{2^3, 2^4, 2^5, 2^6, 2^7, 2^8\}$ increases in setting \(C1\) with \(d=5\).
All methods use \(s=8s_0(n)\) and \(\eps\in\{0.1,0.01\}\).}
\label{fig:sparsrot-runtime}
\end{figure}

Figure~\ref{fig:sparsrot-runtime} reports the CPU runtime of all approximation methods across sample sizes \(n\).
All methods use the same support budget \(s\), and \textsc{SparSROT} uses CSR-based kernel actions.
Dense SROT becomes substantially more expensive as \(n\) increases, whereas \textsc{SparSROT} scales more favorably.
Compared with the other methods, \textsc{SparSROT} also achieves competitive, and often lower, runtime across most problem sizes.
Together with Figure~\ref{fig:RMAE}, these results show that \textsc{SparSROT} improves the computational efficiency of SROT while preserving approximation accuracy.
This advantage is particularly pronounced in the large-\(n\), small-\(\eps\) regimes, where sparse matrix-vector products dominate the computation.

\subsection{Generative Modeling}
We incorporate SROT into the Sinkhorn-type AutoEncoder (AE) framework \citep{tolstikhin2018wasserstein,patrini2020sinkhorn,lisparsink}.
Let $f$ and $g$ denote an encoder and decoder, respectively, and let $p_Z=\mathcal{N}(\mathbf{0},\mathbf{I})$ be the latent prior.
Given samples $\xvec_1,\ldots,\xvec_L\sim p_X$, a Sinkhorn-type AE minimizes a reconstruction loss and a transport discrepancy between the encoded distribution $f_{\#}p_X$ and the prior $p_Z$,
\begin{equation*}
    \min_{f,g}
    \frac{1}{L}\sum_{i=1}^{L}
    c\bigl(\xvec_i,g(f(\xvec_i))\bigr)
    + \gamma\,\mathcal{D}(p_Z,f_{\#}p_X),
\end{equation*}
where $c$ is the reconstruction loss and $\mathcal{D}$ is a latent-space transport regularizer with weight $\gamma > 0$.
We consider two versions of $\mathcal{D}$.
The first is the Sinkhorn divergence $\operatorname{SD}_{\varepsilon}(p_Z,f_{\#}p_X)$, and the second is the debiased SROT divergence
$\operatorname{SRD}_{\varepsilon}(p_Z,f_{\#}p_X)$, defined analogously to the Sinkhorn divergence but with the entropic SROT objective
$\operatorname{SROT}_{\varepsilon}(p_Z,f_{\#}p_X)$, i.e., 
\begin{equation*}
    \begin{aligned}
        \operatorname{SRD}&_\eps(p_Z,f_{\#}p_X)=
        \operatorname{SROT}_\eps(p_Z,f_{\#}p_X)\\
        &- \frac{1}{2} 
        \operatorname{SROT}_\eps (p_Z,p_Z)
        - \frac{1}{2} \operatorname{SROT}_\eps (f_{\#}p_X,f_{\#}p_X).
    \end{aligned}
    \end{equation*}
The orientation of SROT is important in this application.
We place the latent prior $p_Z$ on the hard side and the encoded empirical distribution $f_{\#}p_X$ on the relaxed side. 
This choice preserves the prior distribution while allowing the mini-batch posterior produced by the current encoder to absorb mass perturbations caused by contaminated or out-of-distribution training samples.
For computational efficiency, we use the sparse solver \textsc{SparSROT} to approximate the dense objective $\operatorname{SROT}_{\varepsilon}(p_Z,f_{\#}p_X)$.

We evaluate the resulting models on MNIST using the convolutional autoencoder architecture of prior Sinkhorn AE experiments, with a 10-dimensional latent space.
% To simulate dataset-level corruption, we replace $1\%$ of the MNIST training samples with out-of-distribution FashionMNIST images while keeping the evaluation set clean.
We compare three AE objectives, namely \texttt{Sinkhorn-AE}, \textsc{DenseSROT}\texttt{-AE}, and its sparse approximation \textsc{SparSROT}\texttt{-AE}.
We train all methods from scratch on the 60,000 MNIST training images for 80 epochs using the same hyperparameters and evaluate them on the 10,000 test images.
Table~\ref{tab: AE} reports the Fr\'echet inception distance (FID) and runtime.
The lower FID achieved by \textsc{DenseSROT}\texttt{-AE} relative to \texttt{Sinkhorn-AE} indicates that asymmetric marginal relaxation improves generative quality.
\textsc{SparSROT}\texttt{-AE} achieves comparable FID in less training time.
Thus, \textsc{SparSROT} preserves nearly all the task-level gain of dense SROT while improving computational efficiency.
Appendix~\ref{app:additional-experiments} provides reconstruction and latent interpolation results.

\begin{table}[t]
\centering
\small
\setlength{\tabcolsep}{3pt}
\begin{tabular}{lcc}
\toprule
Method & FID & Epoch time (s)\\
\midrule
\texttt{Sinkhorn-AE} & 62.5 &814.6 \\
\textsc{DenseSROT}\texttt{-AE} & \textbf{49.2} &658.3\\
\textsc{SparSROT}\texttt{-AE} & 49.8 &\textbf{494.9}\\
\bottomrule
\end{tabular}
\caption{FID and training time for AE objectives on MNIST.
Epoch time is the mean CPU time for one training epoch.}
\label{tab: AE}
\end{table}

\subsection{Open-Vocabulary Multi-Label Classification}
\label{sec:vlm}
Multi-label recognition aims to identify both dominant and localized categories present in an image.
CLIP represents an entire image using a global embedding and learns image-text alignment through a contrastive objective
\citep{radford2021learning}.
In the multi-label setting, this global representation tends to be dominated by prominent categories and may underrepresent small or inconspicuous objects \citep{lin2024tagclip,li2025closer}.
We therefore follow a local-to-global approach and extract spatially resolved patch embeddings from the frozen CLIP image encoder.
This decomposition allows each candidate category to match the image regions that provide its local visual evidence.
The resulting image-class scores can rank candidate labels for each image and thereby support open-vocabulary multi-label prediction without dataset-specific training.
% Global CLIP features can suppress small objects, while naive patch averaging dilutes their evidence and max pooling is sensitive to a single false match
% \cite{radford2021learning,lin2024tagclip}.

\paragraph{Problem setup.}
For class $\ell$, let
$\mathbf Q_\ell = (\boldsymbol q_{\ell1},\ldots,\boldsymbol q_{\ell n_\ell})^\top \in \RR^{n_\ell\times d}$ contain the normalized embeddings of its $n_\ell$ prompt templates.
For image $k$, let
$\mathbf X_k=(\xvec_{k1},\ldots,\xvec_{km_k})^\top\in\mathbb{R}^{m_k\times d}$
contain its $m_k$ normalized patch embeddings.
Rather than averaging the prompt embeddings into a single class
prototype \citep{lin2024tagclip}, we retain them as separate support points.
For every class-image pair $(\ell,k)$, we construct the
prompt-patch cost matrix $C^{(\ell,k)}_{ij} = 1-\operatorname{cos}(\boldsymbol q_{\ell i},\xvec_{kj})$.
We set $\a_\ell=\mathbf{1}/n_\ell$ and $\b_k=\mathbf{1}/m_k$ and define $\K^{(\ell,k)}=\exp(-\C^{(\ell,k)}/\eps)$.
For each class-image pair, we solve the SROT objective $\operatorname{SROT}_\eps(\a_\ell,\b_k;\K^{(\ell,k)})$ and use $S_{k\ell}=-\operatorname{SRD}_\eps(\a_\ell,\b_k;\K^{(\ell,k)})$ as the image-class similarity score.
The hard marginal assigns a fixed amount of mass to every prompt, thereby retaining the complementary linguistic realizations of the class.
The relaxed patch marginal allows SROT to assign more mass to regions that support the class and less mass to irrelevant objects or background.
% SROT pooling interpolates between uniform aggregation \citep{lin2024tagclip}, which may dilute localized evidence, and max pooling, which depends entirely on one potentially spurious prompt-patch match.
Collecting the scores over all images and classes produces $\mathbf S = (S_{k\ell})\in\RR^{K\times L}$.
Each row ranks the candidate labels for an image and can be converted into a multi-label prediction through thresholding, whereas each column ranks the images for one class and is used to compute mean average precision (mAP).
% In addition to the scalar score, the transport plan induces class-conditioned patch weights and thus provides a compatible interface for replacing the coarse local scoring stage of TagCLIP.
% The resulting patch-class evidence maps can be passed to its subsequent DMAR and CWR modules for further refinement.

\paragraph{Baselines and results.}
% \texttt{Mean-Pooling} and \texttt{Max-Pooling} aggregate all prompt-patch cosine similarities by their mean and maximum.
\texttt{Mean-Pooling} averages all prompt-patch cosine similarities \citep{lin2024tagclip}.
\texttt{OT-Pooling} fixes both the prompt and patch marginals, whereas \textsc{DenseSROT}\texttt{-Pooling} relaxes the patch marginal \citep{wudata}.
\textsc{SparSROT}\texttt{-Pooling} approximates this dense SROT formulation with our sparse solver.
We also report \texttt{GlobalCLIP}, which uses the global image token and prompt ensemble, as a global semantic reference rather than a strictly matched local pooling baseline.
We consider VOC 2007 \cite{everingham2010pascal} and COCO 2014 \cite{lin2014microsoft}.

As shown in Table~\ref{tab: vlm_effectiveness}, \textsc{DenseSROT}\texttt{-Pooling} achieves the strongest performance among the local patch aggregation methods on both datasets.
Its mAP also remains comparable to that of \texttt{GlobalCLIP}, suggesting that the SROT score retains most of the image-level discriminative information available in the pretrained global representation without additional training.
Our SROT module provides a new local aggregation mechanism for coarse image-class scoring, analogous to TagCLIP's patch-level classification stage, and can be integrated into its local-to-global frameworks for subsequent refinement and potentially more accurate multi-label prediction \citep{lin2024tagclip}.
\textsc{SparSROT} provides a near-lossless sparse approximation of the \textsc{DenseSROT} image-class rankings.
Its computational benefit becomes pronounced in the large category-pool experiment reported in Appendix~\ref{app:additional-experiments}.

\begin{table}[t]
  \centering
  \small
  \setlength{\tabcolsep}{3pt}
  \begin{tabular}{lcc}
    \toprule
    Method & VOC 2007 & COCO 2014 \\
    \midrule
    \texttt{GlobalCLIP} & \textbf{79.46} & \textbf{53.84} \\
    \textsc{DenseSROT}\texttt{-Pooling} & 78.29 & 52.07 \\
    \textsc{SparSROT}\texttt{-Pooling} & $78.05$ & $51.59$ \\
    \texttt{OT-Pooling} & 53.49 & 24.25 \\
    % \texttt{Max-Pooling} & 76.48 & 52.89 \\
    \texttt{Mean-Pooling} & 51.45 & 22.12 \\
    \bottomrule
\end{tabular}
\caption{Multi-label classification mAP across pooling methods.
All methods except \texttt{GlobalCLIP} use the same frozen prompt and patch features.}
\label{tab: vlm_effectiveness}
\end{table}

\section*{Conclusion}
We introduced \textsc{SparSROT}, a Sinkhorn method that uses importance sparsification for SROT.
We derived an SROT-specific certificate from the semi-relaxed optimality conditions.
Unlike UOT certificates at the one-hard-marginal boundary, this certificate retains information from the target prior and local Gibbs geometry, and it recovers the balanced OT sampling rule as the target marginal becomes hard.
A sparse kernel with $\widetilde O(N)$ entries reduces the cost of each Sinkhorn iteration from $O(N^2)$ to $\widetilde O(N)$.
Under mild regularity conditions, we established a high-probability guarantee whose scalar value error vanishes as $N$ grows.
Across synthetic benchmarks, \textsc{SparSROT} yields lower scalar value errors than competing kernel approximations under matched budgets and substantially lower runtime than dense SROT.
We also developed SROT-based modules for generative modeling and open-vocabulary multi-label classification.
The results indicate that asymmetric marginal relaxation offers greater robustness to contaminated samples and more effective aggregation of localized visual evidence than balanced OT.
Beyond these intermediate modules, future work will evaluate SROT in a broader range of end-to-end downstream tasks and assess whether \textsc{SparSROT} preserves the task-level gains provided by SROT while improving computational scalability.

\section*{Acknowledgments}
This work was supported by the National Natural Science Foundation of China (Grant No. 12301381), the National Key R\&D Program of China (Grant No. 2021YFA1001300), and the Fundamental Research Funds for the Central Universities.
\bibliography{ref}

\appendix
\section{Theory Proofs}
\label{app:theory-proofs}

\paragraph{Proof of Proposition~1.}
\begin{proof}
    Let $\gamma_i$ be the multiplier for the $i$th hard row constraint.
    The first-order condition for Equation~(2) is
    \begin{equation*}
        \log(T_{ij}/K_{ij})+\tau\log(r_j/b_j)+\gamma_i=0.
    \end{equation*}
    Solving this condition and normalizing by $\sum_j T_{ij}=a_i$ gives
    \begin{equation*}
        T_{ij}
        =
        \frac{a_i K_{ij}(b_j/r_j)^\tau}{\sum_l K_{il}(b_l/r_l)^\tau}.
    \end{equation*}
    Since $r_j\ge T_{ij}$, the numerator is bounded by
    $a_iK_{ij}(b_j/T_{ij})^\tau$.
    Minimizing the denominator over the simplex gives the lower bound
    \begin{equation*}
        \sum_l K_{il}(b_l/r_l)^\tau
        \ge
        \min_{z\in\Delta^{m-1}}\sum_l K_{il}(b_l/z_l)^\tau .
    \end{equation*}
    The minimizer is proportional to
    $K_{il}^{1/(1+\tau)}b_l^{\tau/(1+\tau)}$, and the minimum value is
    \begin{equation*}
        \left(\sum_l K_{il}^{1/(1+\tau)}
        b_l^{\tau/(1+\tau)}\right)^{1+\tau}.
    \end{equation*}
    Combining the two inequalities gives
    \begin{equation*}
        T_{ij}^{1+\tau}
        \le
        \frac{
        a_i K_{ij} b_j^\tau
        }{
        \left(\sum_l K_{il}^{1/(1+\tau)}
        b_l^{\tau/(1+\tau)}\right)^{1+\tau}
        },
    \end{equation*}
    Taking roots of order $1+\tau$ yields $T_{ij}\le B_{ij}$.
\end{proof}

\paragraph{Proof of Proposition~2.}
The hard-row constraint gives $T_{ij}\le a_i$, and Proposition~1 gives $T_{ij}\le B_{ij}$.
Taking the geometric mean with any exponent $\alpha\in[0,1]$ preserves the upper bound.
When $\tau\to0$, $B_{ij}$ equals $a_iK_{ij}/\sum_lK_{il}$ and $\alpha(\tau)\to0$, so
$w^{\mathrm{srot}}_{ij}\to a_iK_{ij}/\sum_lK_{il}$.
When $\tau\to\infty$, $B_{ij}\to b_j$ and $\alpha(\tau)\to1/2$, so
$w^{\mathrm{srot}}_{ij}\to\sqrt{a_i b_j}$.

\paragraph{Proof of Theorem~1.}
The entropic SROT dual of Equation~(2) can be written as
\begin{equation*}
\begin{aligned}
    \operatorname{SROT}_\eps(\a,\b;\K) 
    = \max_{\bphi \in \RR^n, \bpsi \in \RR^m}
    f_{\rm srot}(\bphi, \bpsi;\K),
\end{aligned}
\end{equation*}
where 
\begin{equation}
\label{eqn: srot_dual}
\begin{aligned}
    f_{\rm srot}(\bphi, \bpsi;\K)
    &:=
    \a^\top \bphi
    -\lambda \b^\top \exp(-\bpsi/\lambda)\\
    &\quad
    -\eps \exp(\bphi/\eps)^\top\K \exp(\bpsi/\eps).
\end{aligned}
\end{equation}
Let $(\bphi^\ast,\bpsi^\ast)$ maximize the dense SROT dual problem $f_{\rm srot}(\cdot, \cdot;\K)$,
and let $(\widetilde{\bphi},\widetilde{\bpsi})$ maximize the sparse dual problem $f_{\rm srot}(\cdot, \cdot;\tK)$.
Equivalently,
\begin{equation*}
\begin{aligned}
    \operatorname{SROT}_\eps(\a,\b;\K) = f_{\rm srot}(\bphi^\ast, \bpsi^\ast;\K),
\end{aligned}
\end{equation*}
and
\begin{equation*}
\begin{aligned}
    \operatorname{SROT}_\eps(\a,\b;\tK) = f_{\rm srot}(\widetilde{\bphi}, \widetilde{\bpsi};\tK).
\end{aligned}
\end{equation*}
Define $b_s = s -N$.
For notational simplicity, we present the analysis for the square case $m=n=N$.
The case $m \ne n$ follows from a similar argument when $\min\{n,m\}\ge \gamma \max\{n,m\}$ for $\gamma \in (0,1]$.

\begin{lemma}
\label{lem:appendix-oscillation}
    Assume $K_{ij}\in[k_{\min},1]$ for all $i,j$.
    The optimal dual pair $(\widetilde{\bphi},\widetilde{\bpsi})$ for the sparse SROT problem $f_{\rm srot}(\cdot,\cdot;\tK)$ satisfies
    \begin{equation}
    \label{eq:optimal-phi-osc-bound}
    \begin{aligned}
        \operatorname{osc}(\widetilde{\bphi})
        &\leq
        (\lam +\eps)\operatorname{osc}(\log\a)
        + \lam \operatorname{osc}(\log\b)\\
        &\qquad\qquad+ 
        (\lam + \eps) \log \rho_r(\tK)
        + \lam \log \rho_c(\tK),
    \end{aligned}
    \end{equation}
    and
    \begin{equation*}
    \begin{aligned}
        \operatorname{osc}(\widetilde{\bpsi})
        \le \lam \operatorname{osc}(\log\a)
        &+ \lam \operatorname{osc}(\log\b)\\
        &+ \lam \log \left(\rho_r(\tK)\rho_c(\tK) \right).
    \end{aligned}
    \end{equation*}
    The optimal dual pair $(\bphi^\ast,\bpsi^\ast)$ for the SROT problem $f_{\rm srot}(\cdot,\cdot;\K)$ satisfies
    \begin{equation*}
    \begin{aligned}
        \operatorname{osc}(\bphi^\ast)
        &\le
        (\lam+\eps)\operatorname{osc}(\log\a)
        +
        \lam\operatorname{osc}(\log\b)  \\
        &\qquad
        +
        (2\lam+\eps)\log (1/k_{\min}),
    \end{aligned}
    \end{equation*}
    and 
    \begin{equation*}
    \begin{aligned}
        \operatorname{osc}(\bpsi^\ast)
        &\le
        \lam\operatorname{osc}(\log\a)
        +
        \lam\operatorname{osc}(\log\b)
        +
        \lam\log (1/k_{\min}).
    \end{aligned}
    \end{equation*}
\end{lemma}

\begin{proof}
    Since $(\widetilde{\bphi},\widetilde{\bpsi})$ is an optimal dual pair, the corresponding scaling vectors satisfy the semi-relaxed Sinkhorn equations
    \begin{equation*}
        \widetilde{\uvec}
        =
        \a\oslash \tK\widetilde{\vvec},
        \qquad
        \widetilde{\vvec}
        =
        \left(
        \b\oslash \tK^\top\widetilde{\uvec}
        \right)^{\tau/(1+\tau)}.
    \end{equation*}
    Define
    \begin{equation*}
        \rho_r(\tK) := 
        \frac{\max_i(\tK\mathbf 1)_i}{\min_i(\tK\mathbf 1)_i},
        \qquad
        \rho_c(\tK):=
        \frac{\max_j(\tK^\top\mathbf 1)_j}{\min_j(\tK^\top\mathbf 1)_j},
    \end{equation*}
    and
    \begin{equation*}
        A_a:=\frac{\max_i a_i}{\min_i a_i},
        \qquad
        A_b:=\frac{\max_j b_j}{\min_j b_j}.
    \end{equation*}
    Let
    \begin{equation*}
        U :=
        \frac{\max_i\widetilde u_i}{\min_i\widetilde u_i},
        \qquad
        V :=
        \frac{\max_j\widetilde v_j}{\min_j\widetilde v_j}.
    \end{equation*}
    
    Since $\tK$ has no empty row,
    \begin{equation*}
        \min_j\widetilde v_j\cdot(\tK\mathbf 1)_i
        \le
        (\tK\widetilde{\vvec})_i
        \le
        \max_j\widetilde v_j\cdot(\tK\mathbf 1)_i.
    \end{equation*}
    Taking the ratio over $i$ gives
    \begin{equation}
    \label{eqn: max_min_Kv}
        \frac{\max_i(\tK\widetilde{\vvec})_i}{\min_i(\tK\widetilde{\vvec})_i} 
        \le 
        \rho_r(\tK) V.
    \end{equation}
    From $\widetilde u_i=a_i/(\tK\widetilde{\vvec})_i$, we have
    \begin{equation}
    \label{eqn: max_min_u}
    \begin{aligned}
        U =
        \frac{\max_i a_i/(\tK\widetilde{\vvec})_i}
        {\min_i a_i/(\tK\widetilde{\vvec})_i}  
        \le
        A_a
        \frac{\max_i(\tK\widetilde{\vvec})_i}
        {\min_i(\tK\widetilde{\vvec})_i}.
        % &\leq
        % \rho_r(\tK)
        % \frac{\max_i a_i}{\min_i a_i}
        % \frac{\max_j\widetilde v_j}{\min_j\widetilde v_j}.
    \end{aligned}
    \end{equation}
    Since $\tK$ has no empty column, the same argument gives
    \begin{equation*}
        \min_i\widetilde u_i\cdot(\tK^\top\mathbf 1)_j
        \le
        (\tK^\top\widetilde{\uvec})_j
        \le
        \max_i\widetilde u_i\cdot(\tK^\top\mathbf 1)_j.
    \end{equation*}
    Therefore,
    \begin{equation*}
        \frac{\max_j (\tK^\top\widetilde{\uvec})_j}
        {\min_j (\tK^\top\widetilde{\uvec})_j}
        \le
        \rho_c(\tK) U.
    \end{equation*}
    Using the second equation of $\widetilde{\vvec}$, we obtain
    \begin{equation*}
    \begin{aligned}
        V
        &=
        \frac{
        \max_j \left(b_j / (\tK^\top\widetilde{\uvec})_j \right)^{\tau/(1+\tau)}
        }{
        \min_j \left(b_j / (\tK^\top\widetilde{\uvec})_j \right)^{\tau/(1+\tau)}
        } \\
        &\le
        \left(
        A_b
        \frac{\max_j (\tK^\top\widetilde{\uvec})_j}{\min_j (\tK^\top\widetilde{\uvec})_j}
        \right)^{\tau/(1+\tau)} \\
        &\le
        \left(
        A_b \rho_c(\tK) U
        \right)^{\tau/(1+\tau)}.
    \end{aligned}
    \end{equation*}
    Combining this with Equation~(\ref{eqn: max_min_u}) yields
    \begin{equation*}
    \begin{aligned}
        V
        \le
        \left(
        A_a A_b \rho_c(\tK)
        \frac{\max_i(\tK\widetilde{\vvec})_i}
        {\min_i(\tK\widetilde{\vvec})_i}
        \right)^{\tau/(1+\tau)}.
    \end{aligned}
    \end{equation*}
    Equation~(\ref{eqn: max_min_Kv}) gives
    \begin{equation*}
    \begin{aligned}
        \frac{\max_i(\tK\widetilde{\vvec})_i}
        {\min_i(\tK\widetilde{\vvec})_i}
        &\le
        \rho_r(\tK) 
        \left(
        A_a A_b \rho_c(\tK)
        \frac{\max_i(\tK\widetilde{\vvec})_i}{\min_i(\tK\widetilde{\vvec})_i}
        \right)^{\tau/(1+\tau)}.
    \end{aligned}
    \end{equation*}
    Rearranging gives
    \begin{equation}
    \label{eq:Y-bound-degree-balance}
        \frac{\max_i(\tK\widetilde{\vvec})_i}
        {\min_i(\tK\widetilde{\vvec})_i}
        \le
        \rho_r(\tK)^{1+\tau}
        \left(
        A_aA_b\rho_c(\tK)
        \right)^\tau.
    \end{equation}
    Substituting this bound into the estimate for $V$ also gives
    \begin{equation}
    \label{eq:V-bound-degree-balance}
        V
        \le
        \left[
        A_aA_b\rho_r(\tK)\rho_c(\tK)
        \right]^\tau.
    \end{equation}
    
    Finally, from $\widetilde u_i(\tK\widetilde{\vvec})_i=a_i$, we have
    \begin{equation*}
        \widetilde\phi_i
        =
        \eps\log a_i
        -
        \eps\log(\tK\widetilde{\vvec})_i.
    \end{equation*}
    Thus
    \begin{equation*}
    \begin{aligned}
        \operatorname{osc}(\widetilde{\bphi})
        &\le
        \eps\operatorname{osc}(\log\a)
        +
        \eps\operatorname{osc}
        \left(
        \log(\tK\widetilde{\vvec})
        \right) \\
        &=
        \eps\operatorname{osc}(\log\a)
        +
        \eps\log 
        \left( \frac{\max_i(\tK\widetilde{\vvec})_i}
        {\min_i(\tK\widetilde{\vvec})_i}\right).
    \end{aligned}
    \end{equation*}
    Using Equation~\eqref{eq:Y-bound-degree-balance} and the identity $\log A_a=\operatorname{osc}(\log\a)$ gives
    \begin{equation*}
    \begin{aligned}
        \operatorname{osc}(\widetilde{\bphi})
        &\le 
        \eps\log A_a
        + \eps \log\left[
        \rho_r(\tK)^{1+\tau}
        \left( A_aA_b\rho_c(\tK)
        \right)^\tau \right]\\
        &=
        (\lam +\eps)\operatorname{osc}(\log\a)
        + \lam \operatorname{osc}(\log\b)\\
        &\qquad\qquad+ 
        (\lam + \eps) \log \rho_r(\tK)
        + \lam \log \rho_c(\tK).
    \end{aligned}
    \end{equation*}
    Similarly, since $\widetilde v_j=\exp(\widetilde\psi_j/\eps)$, we have
    \begin{equation*}
        \operatorname{osc}(\widetilde{\bpsi})
        =
        \eps\log V.
    \end{equation*}
    Using Equation~\eqref{eq:V-bound-degree-balance} gives
    \begin{equation*}
    \begin{aligned}
        \operatorname{osc}(\widetilde{\bpsi})
        \le \lam \operatorname{osc}(\log\a)
        &+ \lam \operatorname{osc}(\log\b)\\
        &+ \lam \log \left(\rho_r(\tK)\rho_c(\tK) \right).
    \end{aligned}
    \end{equation*}

    To verify the claim for the dense optimal dual pair $(\bphi^\ast,\bpsi^\ast)$, we apply the same argument with $\tK$ replaced by $\K$.
Define
\begin{equation*}
    \rho_r(\K):=
    \frac{\max_i(\K\mathbf 1)_i}{\min_i(\K\mathbf 1)_i},
    \qquad
    \rho_c(\K):=
    \frac{\max_j(\K^\top\mathbf 1)_j}{\min_j(\K^\top\mathbf 1)_j}.
\end{equation*}
Since $K_{ij}\in[k_{\min},1]$ for all $i,j$, we have
\begin{equation*}
    k_{\min}N
    \le
    (\K\mathbf 1)_i
    \le
    N,
    \qquad
    k_{\min}N
    \le
    (\K^\top\mathbf 1)_j
    \le
    N.
\end{equation*}
Thus
\begin{equation*}
    \rho_r(\K)\le \frac1{k_{\min}},
    \qquad
    \rho_c(\K)\le \frac1{k_{\min}}.
\end{equation*}
Applying the preceding bounds with $\K$ in place of $\tK$ gives
\begin{equation*}
\begin{aligned}
    \operatorname{osc}(\bphi^\ast)
    &\le
    (\lam+\eps)\operatorname{osc}(\log\a)
    +
    \lam\operatorname{osc}(\log\b)  \\
    &\qquad
    +
    (2\lam+\eps)\log (1/k_{\min}),
\end{aligned}
\end{equation*}
and
\begin{equation*}
\begin{aligned}
    \operatorname{osc}(\bpsi^\ast)
    &\le
    \lam\operatorname{osc}(\log\a)
    +
    \lam\operatorname{osc}(\log\b)
    +
    \lam\log (1/k_{\min}).
\end{aligned}
\end{equation*}
    This proves the claim.
\end{proof}

\begin{corollary}
\label{cor:degree-balance-poisson}
    Assume $K_{ij}\in[k_{\min},1]$ for all $i,j$, and
    $\operatorname{osc}(\log\a)=O(1), \operatorname{osc}(\log\b)=O(1)$.
    For fixed $\lam$ and $\eps$, we have
    \begin{equation*}
        \operatorname{osc}(\bphi^\ast)=O(1),
        \qquad
        \operatorname{osc}(\bpsi^\ast)=O(1).
    \end{equation*}
    Further suppose $p_{ij}\ge c_3/N^2$ for all $i,j$, where $0 < c_3\le1$.
    When $b_s\ge c_4 N\log^4 N$ for $c_4=8/(c_3\log^4 (1+\eta))$, with probability at least $1-O(N^{-2})$, the optimal sparse dual pair satisfies
    \begin{equation*}
        \operatorname{osc}(\widetilde{\bphi})=O(1),
        \qquad
        \operatorname{osc}(\widetilde{\bpsi})=O(1),
    \end{equation*}
    On the same event, the repair step is inactive, implying $\tK = \hK$.
\end{corollary}

\begin{proof}
    We prove the row statement, as the column statement follows identically.
    First, consider the pre-repair sparse kernel $\hK$ and define
    \begin{equation*}
        S_i := (\hK\mathbf 1)_i
        =
        \sum_{j=1}^N \frac{K_{ij}}{p_{ij}^{\ast}}\xi_{ij},
        \qquad
        \xi_{ij}\sim\operatorname{Bernoulli}(p_{ij}^{\ast})
    \end{equation*}
    independently, where $p_{ij}^{\ast}=\min\{1,b_sp_{ij}\}$.
    Then, $\mathbb E S_i = (\K\mathbf 1)_i$.
    Since $p_{ij}\ge c_3/N^2$ and $b_s\ge c_4N\log^4 N$, for all sufficiently large $N$,
    \begin{equation*}
        p_{ij}^{\ast}
        \ge
        \frac{c_3c_4\log^4 N}{N}.
    \end{equation*}
    Let $c_p:=c_3c_4=8/\log^4(1+\eta)$.
    Using $0<K_{ij}\le1$, we have
    \begin{equation*}
        0\le \frac{K_{ij}}{p_{ij}^{\ast}}\xi_{ij}
        \le
        \frac{N}{c_p\log^4 N},
    \end{equation*}
    and
    \begin{equation*}
    \begin{aligned}
        \sum_{j=1}^N \operatorname{Var}
        \left(\frac{K_{ij}}{p_{ij}^{\ast}}\xi_{ij}\right)
        \le 
        \sum_{j=1}^N \frac{K_{ij}^2}{p_{ij}^{\ast}}  
        \le 
        \frac{N (\K\mathbf 1)_i}{c_p\log^4 N}.
    \end{aligned}
    \end{equation*}
    By Bernstein's inequality, for any fixed $\tau\in(0,1)$,
    \begin{equation*}
    \begin{aligned}
        &\mathbb P\left\{
        |S_i-(\K\mathbf 1)_i| \ge \tau(\K\mathbf 1)_i
        \right\}\\
        &\le
        2\exp\left( -
        \frac{\tau^2 (\K\mathbf 1)_i^2 / 2}
        {N (\K\mathbf 1)_i / c_p\log^4 N
        + N \tau(\K\mathbf 1)_i/(3c_p\log^4 N)}
        \right) \\
        &\le
        2\exp(-c_\tau c_p\log^4 N)
    \end{aligned}
    \end{equation*}
    where $c_\tau=\tau^2k_{\min}/(2+2\tau/3)$ depends only on $\tau$ and $k_{\min}$.
    Taking a union bound over $i=1,\ldots,N$ gives, for all sufficiently large $N$,
    \begin{equation*}
        (1-\tau)(\K\mathbf 1)_i
        \le
        (\hK\mathbf 1)_i
        \le
        (1+\tau)(\K\mathbf 1)_i
    \end{equation*}
    simultaneously for all $i$ with probability at least $1-O(N^{-2})$.
    On this event, every row of $\hK$ is nonempty, since
    \begin{equation}
    \label{eqn: K1_lower_bound}
        (\hK\mathbf 1)_i
        \ge
        (1-\tau)k_{\rm min}N>0.
    \end{equation}
    Thus, all rows of $\hK$ are nonempty.
    On the intersection of the row and column events, all rows and columns of $\hK$ are nonempty.
    Hence, the repair step is inactive and $\tK=\hK$.
    Therefore,
    \begin{equation*}
        \frac{\max_i(\tK\mathbf 1)_i}{\min_i(\tK\mathbf 1)_i}
        \le
        \frac{1+\tau}{1-\tau}
        \frac{\max_i(\K\mathbf 1)_i}{\min_i(\K\mathbf 1)_i}
        \le\frac{1+\tau}{(1-\tau)k_{\min}}
        = O(1).
    \end{equation*}
    Thus, $\rho_r(\tK)=O(1)$.
    Applying the same argument to the column sums gives, with probability at least $1-O(N^{-2})$,
    \begin{equation*}
        \rho_c(\tK)
        =
        \frac{\max_j(\tK^\top\mathbf 1)_j}{\min_j(\tK^\top\mathbf 1)_j}
        \le
        \frac{1+\tau}{(1-\tau)k_{\min}}
        =
        O(1).
    \end{equation*}
    % Combining the row and column events proves
    % \begin{equation*}
    %     \rho_r(\tK)=O(1),
    %     \qquad
    %     \rho_c(\tK)=O(1)
    % \end{equation*}
    % with probability at least $1-O(N^{-2})$.
    The final claim follows from Lemma~\ref{lem:appendix-oscillation}.
    If $\operatorname{osc}(\log\a), \operatorname{osc}(\log\b), \rho_r(\tK), \rho_c(\tK)=O(1)$, then
    \begin{equation*}
        \operatorname{osc}(\widetilde{\bphi})=O(1),
        \qquad
        \operatorname{osc}(\widetilde{\bpsi})=O(1).
    \end{equation*}
    This completes the proof.
\end{proof}

% \begin{lemma}
% \label{lem:dual-perturbation}
%     When $\K$ is positive definite and $\tK$ is non-singular, and the condition numbers of $\K$ and $\tK$ are bounded by $c_2$ and $c_2'$, respectively.
%     Assume that there exist constants $c_a, C_{\rm srot}$ such that $n\|\a\|_\infty \leq c_a$ and $\operatorname{osc}(\bphi^\ast) \leq c_{\phi^\ast} \eps, \operatorname{osc}(\widetilde{\bphi}) \leq c_{\widetilde\phi}\eps$. It follows that
%     \begin{equation}
%     \label{eqn: dual_bound}
%     \begin{aligned}
%         &\left|f_{\rm srot}(\bphi^\ast,\bpsi^\ast;\K)
%         - f_{\rm srot}(\widetilde{\bphi},\widetilde{\bpsi};\K)\right|  \\
%         &\quad\le
%         C_{\rm srot}\eps
%         \left(c_2+c_2'\left|1-\frac{\|\tK-\K\|_2}{\|\K\|_2}\right|^{-1}\right)
%         \frac{\|\tK-\K\|_2}{\|\K\|_2},
%     \end{aligned}
%     \end{equation}
%     where $ C_{\rm srot}=\sqrt{c_a}\max\{ e^{c_{\phi^\ast}}, e^{c_{\widetilde\phi}}\}$.
% \end{lemma}

\begin{lemma}
\label{lem:dual-perturbation}
    Let $K_{ij} \in [k_{\min},1]$ for all $i,j$ and $\min_{i} (\tK \mathbf{ 1})_i \geq c_rN$.
    Assume that there exist constants $c_a$ and $L$ such that $N\|\a\|_\infty \leq c_a$ and $\operatorname{osc}(\bpsi^\ast), \operatorname{osc}(\widetilde{\bpsi}) \leq L$.
    Then,
    \begin{equation}
    \label{eqn: dual_bound}
    \begin{aligned}
        \left|f_{\rm srot}(\bphi^\ast,\bpsi^\ast;\K)
        - f_{\rm srot}(\widetilde{\bphi},\widetilde{\bpsi};\tK)\right|
        \le
        \frac{\eps C_{\rm srot}}{N} \|\tK-\K\|_2
        % C_{\rm srot}\eps
        % \left(c_2+c_2'\left|1-\frac{\|\tK-\K\|_2}{\|\K\|_2}\right|^{-1}\right)
        % \frac{\|\tK-\K\|_2}{\|\K\|_2},
    \end{aligned}
    \end{equation}
    where $ C_{\rm srot}=\sqrt{c_a}e^{L/\eps} \max\{1/ c_r,1/k_{\min}\}$.
\end{lemma}

\begin{proof}
    Let
    \begin{equation*}
        \mathbf u^\ast=\exp(\bphi^\ast/\eps),
        \qquad
        \mathbf v^\ast=\exp(\bpsi^\ast/\eps),
    \end{equation*}
    and
    \begin{equation*}
        \widetilde{\mathbf u}=\exp(\widetilde{\bphi}/\eps),
        \qquad
        \widetilde{\mathbf v}=\exp(\widetilde{\bpsi}/\eps).
    \end{equation*}
    Since $(\bphi^\ast,\bpsi^\ast)$ maximizes $f_{\rm srot}(\cdot,\cdot;\K)$ and
    $(\widetilde{\bphi},\widetilde{\bpsi})$ maximizes $f_{\rm srot}(\cdot, \cdot;\tK)$, we have
    \begin{equation*}
        f_{\rm srot}(\bphi^\ast,\bpsi^\ast;\K)
        \ge
        f_{\rm srot}(\widetilde{\bphi},\widetilde{\bpsi};\K),
    \end{equation*}
    and
    \begin{equation*}
        f_{\rm srot}(\widetilde{\bphi},\widetilde{\bpsi};\tK)
        \ge
        f_{\rm srot}(\bphi^\ast,\bpsi^\ast;\tK).
    \end{equation*}
    Thus,
    \begin{equation*}
    \begin{aligned}
        f_{\rm srot}(\bphi^\ast,\bpsi^\ast;\K)
        &-
        f_{\rm srot}(\widetilde{\bphi},\widetilde{\bpsi};\tK)\\
        &\le
        f_{\rm srot}(\bphi^\ast,\bpsi^\ast;\K)
        -
        f_{\rm srot}(\bphi^\ast,\bpsi^\ast;\tK),
    \end{aligned}
    \end{equation*}
    and
    \begin{equation*}
    \begin{aligned}
        f_{\rm srot}(\widetilde{\bphi},\widetilde{\bpsi};\tK)
        &-
        f_{\rm srot}(\bphi^\ast,\bpsi^\ast;\K)\\
        &\le
        f_{\rm srot}(\widetilde{\bphi},\widetilde{\bpsi};\tK)
        -
        f_{\rm srot}(\widetilde{\bphi},\widetilde{\bpsi};\K).
    \end{aligned}
    \end{equation*}
    Therefore,
    \begin{equation}
    \label{eq:srot-comparison-ineq}
    \begin{aligned}
        &\left|
        f_{\rm srot}(\bphi^\ast,\bpsi^\ast;\K)
        -
        f_{\rm srot}(\widetilde{\bphi},\widetilde{\bpsi};\tK)
        \right| \\
        &\le
        \max\Bigg\{
        \left|
        f_{\rm srot}(\bphi^\ast,\bpsi^\ast;\K)
        -
        f_{\rm srot}(\bphi^\ast,\bpsi^\ast;\tK)
        \right|,\\
        &\qquad\qquad\quad\left|
        f_{\rm srot}(\widetilde{\bphi},\widetilde{\bpsi};\tK)
        -
        f_{\rm srot}(\widetilde{\bphi},\widetilde{\bpsi};\K)
        \right|
        \Bigg\}.
    \end{aligned}
    \end{equation}
    
    The first-order optimality condition of
    $f_{\rm srot}(\cdot,\cdot;\K)$ with respect to $\bphi$ gives
    \begin{equation}
    \label{eq:srot-row-foc-dense}
        \mathbf u^\ast \odot (\K\mathbf v^\ast)=\a.
    \end{equation}
    Similarly, the sparse dual optimizer satisfies
    \begin{equation}
    \label{eq:srot-row-foc-sparse}
        \widetilde{\mathbf u}\odot(\tK\widetilde{\mathbf v})=\a.
    \end{equation}
    Using Equation~(\ref{eq:srot-row-foc-dense}), we have
    \begin{equation*}
    \begin{aligned}
        u^\ast_i = \frac{a_i}{(\K\vvec^\ast)_i} 
        \leq \frac{a_i}{Nk_{\min}v_{\min}}.
    \end{aligned}
    \end{equation*}
    Thus, $\|\uvec^\ast\|_2 \leq \|\a\|_2/(Nk_{\min}v_{\min})$.
    Since $\operatorname{osc}(\bpsi^\ast) =\eps\operatorname{osc}(\log \vvec^\ast)\leq L$,
    \begin{equation*}
        \|\vvec^\ast\|_2 
        \le \sqrt N v^\ast_{\max} 
        \le \sqrt N e^{L/\eps}v^\ast_{\min}.
    \end{equation*}
    Hence,
    \begin{equation*}
        \|\uvec^\ast\|_2\|\vvec^\ast\|_2
        \le
        \frac{e^{L/\eps}\|\mathbf a\|_2}{k_{\min}\sqrt N}
        \leq
        \frac{e^{L/\eps} \sqrt{c_a}}{k_{\min}N}.
    \end{equation*}
    The same argument applied to Equation~(\ref{eq:srot-row-foc-sparse}) yields
    \begin{equation*}
        \|\widetilde{\uvec}\|_2\|\widetilde{\vvec}\|_2
        \le
       \frac{e^{L/\eps} \sqrt{c_a}}{c_rN}.
    \end{equation*}
   
    For notational simplicity, here we set $ C_{\rm srot}=\sqrt{c_a}e^{L/\eps}\max\{1/ c_r,1/k_{\min}\}$.
    For the first term,
    \begin{equation*}
    \begin{aligned}
        &\left|
        f_{\rm srot}(\bphi^\ast,\bpsi^\ast;\K)
        -
        f_{\rm srot}(\bphi^\ast,\bpsi^\ast;\tK)
        \right|  \\
        &\quad=
        \eps\left|
        (\mathbf u^\ast)^\top(\tK-\K)\mathbf v^\ast
        \right| \\
        & \quad\leq
        \eps \|\uvec^\ast\|_2\|\vvec^\ast\|_2 \|\tK-\K\|_2\\
        & \quad \leq
        \frac{\eps C_{\rm{srot}} }{N} \|\tK-\K\|_2.
    \end{aligned}
    \end{equation*}
    Similarly, for the second term,
    \begin{equation*}
    \begin{aligned}
        &\left|
        f_{\rm srot}(\widetilde{\bphi},\widetilde{\bpsi};\tK)
        -
        f_{\rm srot}(\widetilde{\bphi},\widetilde{\bpsi};\K)
        \right| \\
        &\quad=
        \eps
        \left|
        \widetilde{\mathbf u}^{\top}(\tK-\K)\widetilde{\mathbf v}
        \right| \\
        & \quad\leq
        \eps \|\widetilde{\uvec}\|_2\|\widetilde{\vvec}\|_2 \|\tK-\K\|_2\\
        & \quad \leq
        \frac{\eps C_{\rm{srot}} }{N} \|\tK-\K\|_2
     \end{aligned}
    \end{equation*}
    Combining the two bounds with Equation~(\ref{eq:srot-comparison-ineq}) proves Equation~(\ref{eqn: dual_bound}).
\end{proof}

\begin{proposition}
\label{prop:repair-concentration}
    Under the regularity conditions,
    (i) $K_{ij} \in [k_{\min},1]$ for all $i,j$, where $k_{\min}>0$ is a constant; 
    (ii) $p_{ij} \ge c_3 / N^2$ for $0< c_3 \leq 1$;
    (iii) $s \geq c_4 N\log^4 (2N) + N$, where $c_4 = 8/ \left(c_3\log^4(1+\eta)\right)$ and $\eta > 0$.
    Then, for $N \geq 76$, we have
    \begin{equation*}
    \begin{aligned}
        &\mathbb P\Bigg\{
        \frac{\|\hK-\K\|_2}{N}
        \ge
        \frac{2\sqrt{2}(2+\eta)}{\sqrt{c_3}}
        \sqrt{
        \frac{N}{b_s}
        }\Bigg\} \\
        &\qquad\qquad\qquad\qquad\le
        2\exp\left(-\frac{16}{\eta^4}\log^4 N\right).
    \end{aligned}
    \end{equation*}
\end{proposition}

\begin{proof}
    For each entry, $\widehat K_{ij}=K_{ij} \xi_{ij}/p_{ij}^{\ast}$, where
    $\xi_{ij}\sim\mathrm{Bernoulli}(p_{ij}^{\ast})$ independently.
    Hence,
    \begin{equation*}
        \mathbb E\left( \widehat K_{ij} \right) = K_{ij},
    \end{equation*}
    and the entries of $\hK$ are independent.
    Condition (ii) implies
    \begin{equation}
    \label{eqn: p_ij_bound}
        p_{ij}^{\ast}
        =
        \min\{1,b_sp_{ij}\}
        \ge
        \frac{c_3b_s}{N^2}.
    \end{equation}
    If $b_sp_{ij}\le1$, then
    $p_{ij}^{\ast}=b_sp_{ij}\ge c_3b_s/N^2$; if $b_sp_{ij}>1$, then
    $p_{ij}^{\ast}=1\ge c_3b_s/N^2$ since $b_s<nm\le N^2$ and $c_3\le1$.
    Since $0 < K_{ij} \leq 1$,
    \begin{equation*}
    \begin{aligned}
        \operatorname{Var} \left( \frac{\widehat K_{ij}}{N}\right) 
        = \frac{K_{ij}^2 (1-p_{ij}^\ast)}{p_{ij}^\ast N^2}
        \le
        \frac{1}{p_{ij}^\ast N^2 }
        \le
        \frac{1}{c_3b_s} 
        := \sigma^2.
    \end{aligned}
    \end{equation*}
    We verify the bounded-interval condition in Theorem~3.1 of
    \citet{achlioptas2007fast}.
    Since
    $\widehat K_{ij}$ takes either the value $K_{ij}/p_{ij}^{\ast}$ or zero, $\widehat K_{ij} / N$ lies in an interval of length at most $L := N/(c_3b_s)$.
    Then,
    \begin{equation*}
    \begin{aligned}
        \frac{L}{\sigma\sqrt{2N}}
        \leq
        \sqrt{\frac{N}{2c_3b_s}}.
    \end{aligned}
    \end{equation*}
    Condition (iii) implies $b_s \geq c_4N\log^4 (2N)$.
    Therefore, by the definition of $c_4$,
    \begin{equation*}
        L
        \le
        \left(
        \frac{\log(1+\eta)}{2\log(2N)}
        \right)^2
        \sigma\sqrt{2N}.
    \end{equation*}
    Applying Theorem~3.1 in \citet{achlioptas2007fast} to
    $\hK / N$ gives
    \begin{equation*}
    \begin{aligned}
        \mathbb P\left\{
        \frac{\|\hK-\K\|_2}{N}
        \ge
        2(2+\eta)\sigma\sqrt{2N}
        \right\}
        \le
        2\exp\left(
        -\frac{16}{\eta^4}\log^4 N
        \right).
    \end{aligned}
    \end{equation*}
    Substituting the definition of $\sigma^2$ yields
    \begin{equation*}
        2(2+\eta)\sigma\sqrt{2N}
        =
        \frac{2\sqrt{2}(2+\eta)}{\sqrt{c_3}}
        \sqrt{
        \frac{N}{b_s}
        }.
    \end{equation*}
\end{proof}

The proof follows the general perturbation framework of \citet{lisparsink}, adapted to the semi-relaxed SROT setting.

\bigskip
% \noindent \textbf{Theorem 1.}
%     \textit{Assume that $\K$ is positive definite with condition number bounded by $c_2$. Suppose further that $K_{ij}\in[k_{\min},1]$ for all $i,j$, where $k_{\min}>0$ is a constant, and that $\operatorname{osc}(\log\a)=O(1), \operatorname{osc}(\log\b)=O(1)$.
%     Under the same sampling conditions in Proposition~\ref{prop:repair-concentration}, for any fixed $\eta>0$, with probability at least
%     \begin{equation*}
%         1 - 2\exp\left(-\frac{16}{\eta^4}\log^4 N\right)
%         - O(N^{-2}),
%     \end{equation*}
%     we have
%     \begin{equation*}
%         \left|
%         f_{\rm srot}(\bphi^\ast,\bpsi^\ast;\K)
%         -
%         f_{\rm srot}(\widetilde{\bphi},\widetilde{\bpsi};\K)
%         \right|
%         \le
%         C\eps
%         \sqrt{\frac{N}{b_s}},
%     \end{equation*}
%     % where $\gamma>0, C= 14\sqrt{2}c_1 C_{\rm srot}(2+\eta)c_2/ \sqrt{c_3} $ and $ C_{\rm srot} = \sqrt{c_a}\max\{e^{c_{\phi^\ast}},e^{c_{\widetilde\phi}}\}.$ 
%     where $C$ is a constant independent of $N$.
%     In particular,
%     \begin{equation*}
%         f_{\rm srot}(\widetilde{\bphi},\widetilde{\bpsi};\K)
%         \le
%         f_{\rm srot}(\bphi^\ast,\bpsi^\ast;\K)
%         +
%         C\eps\sqrt{\frac{N}{b_s}}.
%     \end{equation*}}

\noindent \textbf{Theorem 1.}
    \textit{Assume that $\operatorname{osc}(\log\a)=O(1), \operatorname{osc}(\log\b)=O(1)$.
    Under the same sampling conditions in Proposition~\ref{prop:repair-concentration}, for any fixed $\eta>0$, with probability at least
    \begin{equation*}
        1 - 2\exp\left(-\frac{16}{\eta^4}\log^4 N\right)
        - O(N^{-2}),
    \end{equation*}
    we have
    \begin{equation*}
        \left|
        f_{\rm srot}(\bphi^\ast,\bpsi^\ast;\K)
        -
        f_{\rm srot}(\widetilde{\bphi},\widetilde{\bpsi};\tK)
        \right|
        \le
        C\eps
        \sqrt{\frac{N}{b_s}},
    \end{equation*}
    % where $\gamma>0, C= 14\sqrt{2}c_1 C_{\rm srot}(2+\eta)c_2/ \sqrt{c_3} $ and $ C_{\rm srot} = \sqrt{c_a}\max\{e^{c_{\phi^\ast}},e^{c_{\widetilde\phi}}\}.$
    where $C$ is a constant independent of $N$.
    % In particular,
    % \begin{equation*}
    %     f_{\rm srot}(\widetilde\bphi,\widetilde\bpsi;\tK)
    %     \le
    %     f_{\rm srot}(\bphi^\ast,\bpsi^\ast;\K)
    %     +
    %     C\eps\sqrt{\frac{N}{b_s}}.
    % \end{equation*}
    }

\begin{proof}
    By Corollary~\ref{cor:degree-balance-poisson}, with probability at least $1-O(N^{-2})$, we have $\operatorname{osc}(\widetilde{\bphi})=O(1)$, $\operatorname{osc}(\widetilde{\bpsi})=O(1)$, and $\tK=\hK$.
    The same corollary also gives the deterministic bounds $\operatorname{osc}(\bphi^\ast)=O(1)$ and $\operatorname{osc}(\bpsi^\ast)=O(1)$.
    Since $\eps$ is fixed, there exists a constant $L$, independent of $N$, such that
    \begin{equation*}
        \operatorname{osc}(\bpsi^\ast)\le L,
        \qquad
        \operatorname{osc}(\widetilde{\bpsi})\le L.
    \end{equation*}
    Setting $\tau=1/2$ and $c_r=k_{\min}/2$ in Equation~(\ref{eqn: K1_lower_bound}) gives $\min_{i} (\tK \mathbf{ 1})_i \geq c_rN$.
    Since $\operatorname{osc}(\log \a) = O(1)$ and $\a \in \Delta^N$, $N\|\a\|_\infty \le c_a$ also holds for some constant $c_a>0$.
    Therefore, all conditions in Lemma~\ref{lem:dual-perturbation} hold on the degree-balance event, with
    \begin{equation*}
        C_{\rm srot}
        =2\sqrt{c_a}e^{L/\eps}/k_{\min},
    \end{equation*}
    where $C_{\rm srot}$ is independent of $N$.
    Define $A_\eta = 2\sqrt{2}(2+\eta) / \sqrt{c_3}$.
    By Proposition~\ref{prop:repair-concentration}, for any fixed $\eta > 0$, with probability at least
    \begin{equation*}
        1 - 2\exp\left(-\frac{16}{\eta^4}\log^4 N\right),
    \end{equation*}
    the pre-repair sparse kernel $\hK$ satisfies the relative spectral bound.
    On the degree-balance event, $\tK=\hK$, so the same bound holds for $\tK$ on the intersection event.
    \begin{equation*}
    \begin{aligned}
        \frac{\|\tK-\K\|_2}{N}
        &\le
        A_\eta \sqrt{\frac{N}{b_s}}.
    \end{aligned}
    \end{equation*}

    Taking a union bound over the kernel-concentration event and the degree-balance event, both events hold simultaneously with probability at least
    \begin{equation*}
        1 -
        2\exp\left(-\frac{16}{\eta^4}\log^4 N\right)
        - O(N^{-2}).
    \end{equation*}
    On this intersection event, Lemma~\ref{lem:dual-perturbation} gives
    \begin{equation*}
    \begin{aligned}
        &\left|f_{\rm srot}(\bphi^\ast,\bpsi^\ast;\K)
        - f_{\rm srot}(\widetilde{\bphi},\widetilde{\bpsi};\tK)\right|  \\
        &\le
        \frac{\eps C_{\rm srot}}{N} \|\tK-\K\|_2\\
        &\le
        \eps A_\eta C_{\rm srot}
        \sqrt{\frac{N}{b_s}}.
    \end{aligned}
    \end{equation*}
    Setting $C = A_\eta C_{\rm srot}$ proves the claim.
\end{proof}

\paragraph{Proof of Theorem~2}
Since every row and column of $\tK$ contains at least one positive entry, the sparse semi-relaxed Sinkhorn updates are well-defined on the repaired support.
Let
\begin{equation*}
    \uvec^{(t)}=\exp(\bphi^{(t)}/\eps),
    \qquad
    \vvec^{(t)}=\exp(\bpsi^{(t)}/\eps).
\end{equation*}
The log-domain updates in Algorithm~1 are
\begin{equation}
\label{eqn: update_phi}
    \bphi^{(t)} = 
    \eps \left[ 
    \log\a - \log\left(\tK \vvec^{(t-1)}
    \right) \right],
\end{equation}
and
\begin{equation}
\label{eqn: update_psi}
    \bpsi^{(t)}
    = \frac{\lam\eps}{\lam+\eps}
    \left[ \log\b -
    \log\left(\tK^\top\uvec^{(t)}\right)
    \right].
\end{equation}

\begin{lemma}
\label{lem:sparse-oscillation-bound}
    Let $\mathcal S=\{(i,j):\widetilde K_{ij}>0\}$ be the support of the repaired sparse kernel $\tK$.
    % Assume that every row and every column of $\tK$ contains at least one positive entry.
    Define $\underline k_{\mathcal S} := \min_{(i,j)\in\mathcal S}\widetilde K_{ij}$ and $\overline k_{\mathcal S} := \max_{(i,j)\in\mathcal S}\widetilde K_{ij}$.
    Let $d_{\rm r}:=\max_i |\{j:(i,j)\in\mathcal S\}|$ and $d_{\rm c}:=\max_j |\{i:(i,j)\in\mathcal S\}|$.
    Define 
    \begin{equation*}
        A_{\tK} := 
        \operatorname{osc}(\log\a) 
        + \log\left( \frac{d_{\rm r}\overline k_{\mathcal S}}{\underline k_{\mathcal S}}\right),
    \end{equation*}
    and
    \begin{equation*}
        B_{\tK} :=
        \operatorname{osc}(\log\b)
        +
        \log\left(
        \frac{d_{\rm c}\overline k_{\mathcal S}}
        {\underline k_{\mathcal S}}
        \right).
    \end{equation*}
    Then, the semi-relaxed Sinkhorn iterates in Algorithm~1 on $\tK$ satisfy
    \begin{equation}
    \label{eq:sparse-osc-bound}
        \operatorname{osc}(\bphi^{(t)})
        \le
        R_{\tK},
        \qquad
        \operatorname{osc}(\bpsi^{(t)})
        \le
        R_{\tK},
    \end{equation}
    where
    \begin{equation*}
        R_{\tK} :=
        (\eps+\lam) A_{\tK} + \lam B_{\tK}.
    \end{equation*}
    The same bound holds for the optimal dual pair
    $(\widetilde{\bphi},\widetilde{\bpsi})$.
\end{lemma}

\begin{proof}
    For any row $i$, since the row support is nonempty,
    \begin{equation*}
        \underline k_{\mathcal S} \min_j v_j^{(t-1)}
        \le
        (\tK \vvec^{(t-1)})_i
        \le
        d_{\rm r}\overline k_{\mathcal S} \max_j v_j^{(t-1)}.
    \end{equation*}
    Therefore,
    \begin{equation}
    \label{eqn: osc_Kv}
        \operatorname{osc} 
        \left( \log(\tK \vvec^{(t-1)}) \right)
        \le
        \log \left(
        \frac{d_{\rm r}\overline k_{\mathcal S}}
        {\underline k_{\mathcal S}} \right)
        +
        \operatorname{osc}
        \left( \log \vvec^{(t-1)} \right).
    \end{equation}
    Taking oscillations on both sides of Equation~(\ref{eqn: update_phi}) gives
    \begin{equation}
    \label{eqn: phi1}
    \begin{aligned}
        \operatorname{osc}(\bphi^{(t)})
        &=
        \eps \operatorname{osc} \left( 
        \log \a - \log(\tK \vvec^{(t-1)}) 
        \right) \\
        &\leq
        \eps\operatorname{osc}(\log\a)
        +
        \eps\operatorname{osc}
        \left( \log(\tK \vvec^{(t-1)}) \right)\\
        &\le 
        \eps A_{\tK} + \eps\operatorname{osc}
        \left( \log \vvec^{(t-1)} \right)\\
        &=
        \eps A_{\tK} + \operatorname{osc}(\bpsi^{(t-1)}).
    \end{aligned}
    \end{equation}
    The third inequality follows from Equation~(\ref{eqn: osc_Kv}), and the last equality uses $\log \vvec^{(t-1)} = \bpsi^{(t-1)}/\eps$.
    Similarly, for any column $j$,
    \begin{equation*}
        \underline k_{\mathcal S}
        \min_i u_i^{(t)}
        \le
        (\tK^\top \uvec^{(t)})_j
        \le
        d_{\rm c}\overline k_{\mathcal S}
        \max_i u_i^{(t)}.
    \end{equation*}
    Hence,
    \begin{equation*}
        \operatorname{osc}
        \left( \log(\tK^\top \uvec^{(t)}) \right)
        \le
        \log\left(
        \frac{d_{\rm c}\overline k_{\mathcal S}}
        {\underline k_{\mathcal S}}
        \right)
        + 
        \operatorname{osc}
        \left( \log \uvec^{(t)} \right).
        % \frac{1}{\eps}
        % \operatorname{osc}(\widetilde{\bphi}_{\tK}^{(t)}).
    \end{equation*}
    Using the update for $\bpsi^{(t)}$ in Equation~(\ref{eqn: update_psi}) gives
    \begin{equation}
    \label{eqn: phi2}
        \operatorname{osc}(\bpsi^{(t)})
        \le
        \frac{\lam\eps}{\lam+\eps} B_{\tK}
        +
        \frac{\lam}{\lam+\eps}
        \operatorname{osc}(\bphi^{(t)}).
    \end{equation}
    Combining the two inequalities~(\ref{eqn: phi1}) and~(\ref{eqn: phi2}) yields
    \begin{equation*}
    \begin{aligned}
        \operatorname{osc}(\bpsi^{(t)})
        &\le
        \frac{\lam\eps}{\lam+\eps}
        \left( A_{\tK}+B_{\tK}\right)
        +
        \frac{\lam}{\lam+\eps}
        \operatorname{osc}(\bpsi^{(t-1)}).
    \end{aligned}
    \end{equation*}
    Since $\lam/(\lam+\eps)<1$, iterating this inequality gives
    \begin{equation*}
    \begin{aligned}
        \operatorname{osc}(\bpsi^{(t)})
        &\le
        \frac{\lam\eps/(\lam+\eps)}{1-\lam/(\lam+\eps)}
        \left(A_{\tK}+B_{\tK}\right) \\
        &= 
        \lam \left(A_{\tK}+B_{\tK}\right).
    \end{aligned}
    \end{equation*}
    Substituting this bound into the estimate for
    $\operatorname{osc}(\bphi^{(t)})$ gives
    \begin{equation*}
        \operatorname{osc}(\bphi^{(t)})
        \le \eps A_{\tK}
        + \lam \left(A_{\tK}+B_{\tK}\right).
    \end{equation*}
    Thus, both oscillations are bounded by $R_{\tK}$.
    
    The same bound also holds for the optimal support-restricted dual pair $(\widetilde{\bphi},\widetilde{\bpsi})$. 
    The optimality conditions imply that $(\widetilde{\bphi},\widetilde{\bpsi})$ satisfies the same equations as the semi-relaxed Sinkhorn updates.
    Repeating the preceding oscillation estimates with $(\widetilde{\bphi}^{(t)},\widetilde{\bpsi}^{(t)})$ replaced by $(\widetilde{\bphi},\widetilde{\bpsi})$ yields the desired bound.
    This proves the claim.
\end{proof}

\begin{corollary}
\label{cor:sparse-oscillation-from-sampling}
    Assume $K_{ij} \in [k_{\min},1]$ for all $i,j$, and $p_{ij}\ge c_3/N^2$ for $0 < c_3 \leq 1$.
    The sparse semi-relaxed Sinkhorn iterates in Algorithm~1 satisfy
    \begin{equation*}
        \operatorname{osc}(\bphi^{(t)})
        \le R_{\tK},
        \qquad
        \operatorname{osc}(\bpsi^{(t)})
        \le R_{\tK},
    \end{equation*}
    where one may take
    \begin{equation*}
    \begin{aligned}
        R_{\tK}
        &= 
        (\eps + \lam) \operatorname{osc}(\log\a) 
        + \lam \operatorname{osc}(\log\b)\\
        &\qquad \qquad +
        (\eps + 2\lam)
        \log\left( \frac{N^3}{c_3b_sk_{\min}} \right).
    \end{aligned}
    \end{equation*}
    Suppose further that $\operatorname{osc}(\log\a)=O(1)$ and $\operatorname{osc}(\log\b)=O(1)$.
    When $b_s \geq c_4N\log^4 (2N)$ for $c_4>0$, we have
    \begin{equation*}
        R_{\tK} = O(\log N).
    \end{equation*}
\end{corollary}

\begin{proof}
    By Lemma~\ref{lem:sparse-oscillation-bound}, it suffices to upper bound
    $A_{\tK}$ and $B_{\tK}$ in terms of the sampling parameters.
    On the support $\mathcal S=\{(i,j):\widetilde K_{ij}>0\}$, every repaired entry
    is either a sampled entry $K_{ij}/p_{ij}^\ast$ or a repaired entry $K_{ij}$.
    Since $K_{ij}\in[k_{\min},1]$ and $p_{ij}^\ast\le1$, we have
    \begin{equation*}
        \underline k_{\mathcal S} =
        \min_{(i,j)\in\mathcal S}\widetilde K_{ij}
        \ge k_{\min}.
    \end{equation*}
    Equation~(\ref{eqn: p_ij_bound}) also implies
    \begin{equation*}
        \frac{K_{ij}}{p_{ij}^\ast}
        \le \frac{N^2}{c_3b_s},
    \end{equation*}
    while each repaired entry satisfies $K_{ij}\le1$.
    Since $b_s<N^2$ and
    $c_3\le1$, we have $1\le N^2/(c_3b_s)$, and hence
    \begin{equation*}
        \overline k_{\mathcal S}
        =
        \max_{(i,j)\in\mathcal S}\widetilde K_{ij}
        \le
        \frac{N^2}{c_3b_s}.
    \end{equation*}
    Since $d_{\rm r}\le N$ and $d_{\rm c}\le N$,
    \begin{equation*}
        \frac{d_{\rm r}\overline k_{\mathcal S}}
        {\underline k_{\mathcal S}}
        \le
        \frac{N^3}{c_3b_sk_{\min}},
        \qquad
        \frac{d_{\rm c}\overline k_{\mathcal S}}
        {\underline k_{\mathcal S}}
        \le
        \frac{N^3}{c_3b_sk_{\min}}.
    \end{equation*}
    Substituting these bounds into the definitions of $A_{\tK}$ and $B_{\tK}$ in
    Lemma~\ref{lem:sparse-oscillation-bound} gives
    \begin{equation*}
    \begin{aligned}
        R_{\tK}
        &=
        (\eps+\lam)\operatorname{osc}(\log\a)
        +
        \lam\operatorname{osc}(\log\b) \\
        &\quad+
        (\eps+2\lam)
        \log\left(
        \frac{N^3}{c_3b_sk_{\min}}
        \right).
    \end{aligned}
    \end{equation*}
    This proves the claim.
\end{proof}

\begin{proposition}
\label{prop:sparsrot-iteration-complexity}
    Let $(\bphi^{(t)},\bpsi^{(t)})$ be the iterates generated by Algorithm~1, initialized with $\bpsi^{(0)}=\mathbf 0$.
    Define $\beta := \lam /(\lam+\eps)$ and $D_0:=\|\bpsi^{(1)}\|_\infty$.
    Then, for all $t\ge2$,
    \begin{equation}
    \label{eq:potential-stop-rate}
        \|\bphi^{(t)}-\bphi^{(t-1)}\|_1
        +
        \|\bpsi^{(t)}-\bpsi^{(t-1)}\|_1
        \le
        N(1+\beta)D_0\beta^{t-2}.
    \end{equation}
    Consequently, for any stopping tolerance $\delta>0$, Algorithm~1 terminates once
    \begin{equation}
    \label{eq:potential-stop-iteration}
        t \ge 2 +
        \frac{ \log\left(N(1+\beta)D_0/\delta\right)}
        {\log\left(1/\beta\right)}.
    \end{equation}
\end{proposition}

\begin{proof}
    We first show that the $\bpsi$ update is a contraction in the $\ell_\infty$ norm.
    For two vectors $\bpsi$ and $\bpsi'$, let $\vvec=\exp(\bpsi/\eps), \vvec'=\exp(\bpsi'/\eps)$.
    Set $r := \|\bpsi-\bpsi'\|_\infty$.
    Then, componentwise,
    \begin{equation*}
        e^{-r/\eps} \vvec'
        \le \vvec \le
        e^{r/\eps} \vvec'.
    \end{equation*}
    Since $\tK$ is nonnegative and has no empty row,
    \begin{equation*}
        e^{-r/\eps} \tK\vvec'
        \le \tK\vvec \le
        e^{r/\eps} \tK\vvec'.
    \end{equation*}
    Taking logarithms gives
    \begin{equation*}
        \left\| \log(\tK\vvec)-\log(\tK\vvec') \right\|_\infty
        \le \frac{r}{\eps}.
    \end{equation*}
    Therefore, the $\bphi$ update is nonexpansive.
    \begin{equation}
    \label{eq:phi-nonexpansive}
        \|\bphi-\bphi'\|_\infty
        =
        \eps \left\|
        \log(\tK\vvec)-\log(\tK\vvec')
        \right\|_\infty
        \leq 
        \|\bpsi-\bpsi'\|_\infty.
    \end{equation}
    Applying the same argument to any $\uvec=\exp(\bphi/\eps)$ and $\uvec'=\exp(\bphi'/\eps)$ gives
    \begin{equation*}
        \left\| 
        \log(\tK^\top \uvec) - \log(\tK^\top \uvec')
        \right\|_\infty
        \le
        \frac{\|\bphi-\bphi'\|_\infty}{\eps}.
    \end{equation*}
    % 略略略
    % 捣乱捣乱捣乱
    % 走来走去走来走去
    % 啊啊啊啊啊啊啊啊啊啊啊啊啊啊啊啊啊啊啊
    % jinzhidaoluan
    % codex用得抓狂
    Substituting $\vvec=\vvec^{(t-1)}$, $\vvec'=\vvec^{(t-2)}$, $\bphi=\bphi^{(t)}$, $\bphi'=\bphi^{(t-1)}$, $\bpsi=\bpsi^{(t-1)}$, $\bpsi'=\bpsi^{(t-2)}$, $\uvec=\uvec^{(t)}$, and $\uvec'=\uvec^{(t-1)}$ gives
    \begin{equation}
    \label{eq:psi-contraction}
    \begin{aligned}
        &\|\bpsi^{(t)}-\bpsi^{(t-1)}\|_\infty\\
        &=
        \frac{\lambda\eps}{\lambda+\eps}
        \left\|
        \log(\tK^\top \uvec^{(t)})
        -
        \log(\tK^\top \uvec^{(t-1)})
        \right\|_\infty\\
        &\le
        \beta
        \|\bpsi^{(t-1)}-\bpsi^{(t-2)}\|_\infty.
    \end{aligned}
    \end{equation}
    Iterating Equation~(\ref{eq:psi-contraction}) yields
    \begin{equation}
    \label{eq:psi-increment-bound}
        \|\bpsi^{(t)}-\bpsi^{(t-1)}\|_\infty
        \le
        D_0\beta^{t-1}
    \end{equation}
    since $\bpsi^{(0)}=\mathbf{0}$.
    Similarly, Equation~(\ref{eq:phi-nonexpansive}) gives
    \begin{equation}
    \label{eq:phi-increment-bound}
        \|\bphi^{(t)}-\bphi^{(t-1)}\|_\infty
        \le
        D_0\beta^{t-2}.
    \end{equation}
    Using $\|x\|_1\le N\|x\|_\infty$ in Equations~(\ref{eq:psi-increment-bound}) and~(\ref{eq:phi-increment-bound}) gives
    \begin{equation*}
    \begin{aligned}
        &\|\bphi^{(t)}-\bphi^{(t-1)}\|_1
        +
        \|\bpsi^{(t)}-\bpsi^{(t-1)}\|_1 \\
        &\quad\le
        ND_0\beta^{t-2}
        +
        ND_0\beta^{t-1}
        =
        N(1+\beta)D_0\beta^{t-2}.
    \end{aligned}
    \end{equation*}
    This proves Equation~(\ref{eq:potential-stop-rate}).
    
    The stopping criterion is satisfied whenever
    \begin{equation*}
        N(1+\beta)D_0\beta^{t-2} \le \delta.
    \end{equation*}
    Equivalently,
    \begin{equation*}
        \beta^{t-2}
        \le
        \frac{\delta}{N(1+\beta)D_0}.
    \end{equation*}
    Taking logarithms gives
    Equation~(\ref{eq:potential-stop-iteration}).
\end{proof}

\bigskip

\noindent \textbf{Theorem 2.}
\textit{
    The number of Sinkhorn iterations in Algorithm~1 is satisfies
    \begin{equation*}
        T \leq 2 + \frac{ \log\left(N(1+\beta)\|\bpsi^{(1)}\|_\infty/\delta\right)}
        {\log\left(1/\beta\right)},
    \end{equation*}
    where $\beta=\lam / (\lam+\eps)$.
    Under the same conditions as Theorem~1,
    if $\operatorname{nnz}(\tK)=O(s)$, the total computational cost of Algorithm~1 is
    \begin{equation*}
        O \left(N^2 + s \log \left(\frac{N\log N}{\delta}\right)\right)
    \end{equation*}
    with fixed $\lam$ and $\eps$.
}

\begin{proof}
    Under the stated sampling and regularity assumptions, Corollary~\ref{cor:sparse-oscillation-from-sampling} gives
    \begin{equation*}
        \operatorname{osc}(\bpsi^{(1)}) \le R_{\tK} = O(\log N).
    \end{equation*}
    Let
    \begin{equation*}
        R_a=\operatorname{osc}(\log\a),
        \qquad
        R_b=\operatorname{osc}(\log\b).
    \end{equation*}
    Since $\a,\b\in\Delta^{N-1}$, we have
    \begin{equation*}
        \min_i a_i \ge \frac{e^{-R_a}}{N},
        \qquad
        \min_j b_j \ge \frac{e^{-R_b}}{N}.
    \end{equation*}
    To see this, $\max_i a_i/\min_i a_i\le e^{R_a}$ and
    $1=\sum_i a_i\le N\max_i a_i\le Ne^{R_a}\min_i a_i$.
    The same argument applies to $\b$.
    Hence, if
    $R_a=O(1)$ and $R_b=O(1)$, then
    \begin{equation*}
        \|\log\a\|_\infty=O(\log N),
        \qquad
        \|\log\b\|_\infty=O(\log N).
    \end{equation*}
    
    We now use the first Sinkhorn update.
    Since $\bpsi^{(0)}=\mathbf 0$,
    \begin{equation*}
        \exp(\bphi^{(1)}/\eps)
        =
        \a\oslash \tK\mathbf 1.
    \end{equation*}
    For every nonzero entry of the repaired sparse kernel, the construction gives
    \begin{equation*}
        k_{\min} 
        \le \widetilde K_{ij}
        \le \frac{N^2}{c_3b_s} 
        \quad \text{for } (i,j) \in \mathcal{S}.
    \end{equation*}
    The lower bound follows from $K_{ij}\ge k_{\min}$ and $p_{ij}^\ast\le 1$, while the upper bound follows from
    $p_{ij}^\ast\ge c_3b_s/N^2$.
    Since each row of $\tK$ is nonempty after repair, we have
    \begin{equation*}
        k_{\min}
        \le (\tK\mathbf 1)_i
        \le \frac{N^3}{c_3b_s}.
    \end{equation*}
    Consequently,
    \begin{equation*}
        \frac{c_3b_s}{N^3}a_i
        \le \exp(\phi_i^{(1)}/\eps)
        \le \frac{a_i}{k_{\min}}.
    \end{equation*}
    Since each column of $\tK$ is nonempty, for every $j$,
    \begin{equation*}
    \begin{aligned}
        \left(\tK^\top e^{\bphi^{(1)}/\eps}\right)_j
        &\ge
        k_{\min}\cdot
        \frac{c_3b_s}{N^3}\min_i a_i  \\
        &\ge
        \frac{c_3b_s k_{\min} e^{-R_a}}{N^4}.
    \end{aligned}
    \end{equation*}
    On the other hand,
    \begin{equation*}
    \begin{aligned}
        \left(\tK^\top e^{\bphi^{(1)}/\eps}\right)_j
        &\le
        \sum_{i=1}^N
        \frac{N^2}{c_3b_s}\cdot \frac{a_i}{k_{\min}} \\
        &=
        \frac{N^2}{c_3b_sk_{\min}}.
    \end{aligned}
    \end{equation*}
    Therefore,
    \begin{equation*}
        \left\|
        \log\left(\tK^\top e^{\bphi^{(1)}/\eps}\right)
        \right\|_\infty
        =
        O(\log N),
    \end{equation*}
    provided that $b_s$ is polynomial in $N$, $k_{\min}^{-1}$ is polynomial in $N$, and $R_a=O(1)$.
    
    Finally, the first $\bpsi$ update gives
    \begin{equation*}
        \bpsi^{(1)}
        =
        \frac{\lam\eps}{\lam+\eps}
        \left[
        \log\b
        -
        \log\left(\tK^\top e^{\bphi^{(1)}/\eps}\right)
        \right].
    \end{equation*}
    Thus, for fixed $\lam$ and $\eps$,
    \begin{equation*}
    \begin{aligned}
        \|\bpsi^{(1)}\|_\infty
        &\le
        \frac{\lam\eps}{\lam+\eps}
        \left(
        \|\log\b\|_\infty
        +
        \left\|
        \log\left(\tK^\top e^{\bphi^{(1)}/\eps}\right)
        \right\|_\infty
        \right) \\
        &= O(\log N).
    \end{aligned}
    \end{equation*}
    Substituting this bound into Equation~(8) gives
    \begin{equation*}
        T = O \left( \log \left(\frac{N\log N}{\delta}\right)\right).
    \end{equation*}
    The stated computational complexity follows when $\operatorname{nnz}(\tK)=O(s)$.
\end{proof}

% \bigskip
% \noindent \textbf{Corollary 1 }(Computational complexity of \textsc{SparSROT})\textbf{.}
% \textit{
%     Under the same settings in Theorem~\ref{thm: L_complexity}, if $\operatorname{nnz}(\tK)=O(s)$, the total computational cost of Algorithm~\ref{alg:sparsrot} is
%     \begin{equation*}
%     % \label{eq:sparsrot-total-complexity}
%         O \left(N^2 + s \log \left(\frac{N\log N}{\delta}\right)\right).
%     \end{equation*}
% }

\section{Additional Experiment Results}
\label{app:additional-experiments}

\subsection{Feasibility Repair}

\begin{figure*}[t]
\centering
\includegraphics[width=\linewidth]{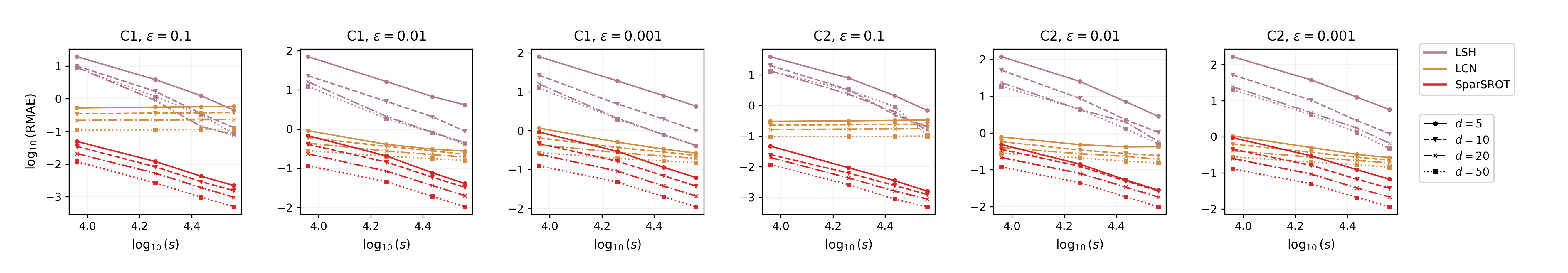}
\caption{RMAE versus the sparse support budget $s$ for \textsc{SparSROT} and the two additional baselines, \texttt{LSH-SROT} and \texttt{LCN-SROT}, under settings C1 and C2 with $\varepsilon \in \{0.1, 0.01, 0.001\}$. 
All configurations match those in Figure~2.}
\label{fig:RMAE_LSH}
\end{figure*}

\begin{algorithm}[t]
\caption{\textsc{Repair}}
\label{alg: repair}
\begin{algorithmic}[1]
     \STATE \textbf{Input:} $\K$, $\hK$
    \STATE \textbf{Initialize:} 
    $\tK \gets \hK$;
    $\mathcal S_r\gets\{i:\widetilde K_{ij}=0,\ \forall j\}$,\\
    $\mathcal S_c\gets\{j:\widetilde K_{ij}=0,\ \forall i\}$
    \IF{$|\mathcal S_r|\ge |\mathcal S_c|$}
        \FOR{$i\in\mathcal S_r$}
            \IF{$\mathcal S_c\neq\varnothing$}
                \STATE $j^{\rm rep}\in\arg\max_{j\in\mathcal S_c}p_{ij}^{\ast}$, $\mathcal S_c\gets\mathcal S_c\setminus\{j^{\rm rep}\}$
            \ELSE
                \STATE $j^{\rm rep}\in\arg\max_jp_{ij}^{\ast}$
            \ENDIF
            \STATE $\widetilde K_{ij^{\rm rep}}\gets K_{ij^{\rm rep}}$
        \ENDFOR
    \ELSE
        \FOR{$j\in\mathcal S_c$}
            \IF{$\mathcal S_r\neq\varnothing$}
                \STATE $i^{\rm rep}\in\arg\max_{i\in\mathcal S_r}p_{ij}^{\ast}$, $\mathcal S_r\gets\mathcal S_r\setminus\{i^{\rm rep}\}$
            \ELSE
                \STATE $i^{\rm rep}\in\arg\max_ip_{ij}^{\ast}$
            \ENDIF
            \STATE $\widetilde K_{i^{\rm rep}j}\gets K_{i^{\rm rep}j}$
        \ENDFOR
    \ENDIF
    \STATE \textbf{Output:} $\tK$
\end{algorithmic}
\end{algorithm}

Algorithm~\ref{alg: repair} repairs empty rows and columns of $\widehat{\K}$ to ensure well-defined sparse Sinkhorn iterations.
It first pairs empty rows with empty columns so that each insertion repairs both simultaneously, and then repairs any remaining empty rows or columns individually.
This procedure adds the minimum possible number of entries, $\max\{|\mathcal S_r|,|\mathcal S_c|\}$.
Each entry is placed at the admissible coordinate with the largest inclusion probability $p_{ij}^{\ast}$, favoring entries that were most
likely to be retained by the original sampling scheme.

\subsection{Simulation Results}
The detailed simulation settings $C1$ and $C2$ for generating $\a$, $\b$, $\{\xvec_i\}_{i=1}^n$, and $\{\yvec_j\}_{j=1}^m$ are as follows.
\begin{itemize}
    \item[\textbf{C1.}]  $\a \sim \mathcal{N}\left(\frac{1}{3},\frac{1}{25}\right), \b \sim \mathcal{N}\left(\frac{1}{2},\frac{1}{25}\right)$;
    $\xvec_i,\yvec_j \sim \mathcal{U}[0,1]^d$.
    \item[\textbf{C2.}]  $\a \sim \mathcal{N}\left(\frac{1}{3},\frac{1}{25}\right), \b \sim \mathcal{N}\left(\frac{1}{2},\frac{1}{25}\right)$;
    $\xvec_i,\yvec_j \sim \mathcal{N}(\mathbf 0_d,\boldsymbol\Sigma)$ with
    $\Sigma_{lk}=0.2^{|l-k|}$ for $(l,k)\in[d]\times[d]$.
\end{itemize}

\begin{figure}[H]
\centering
\includegraphics[width=\columnwidth]{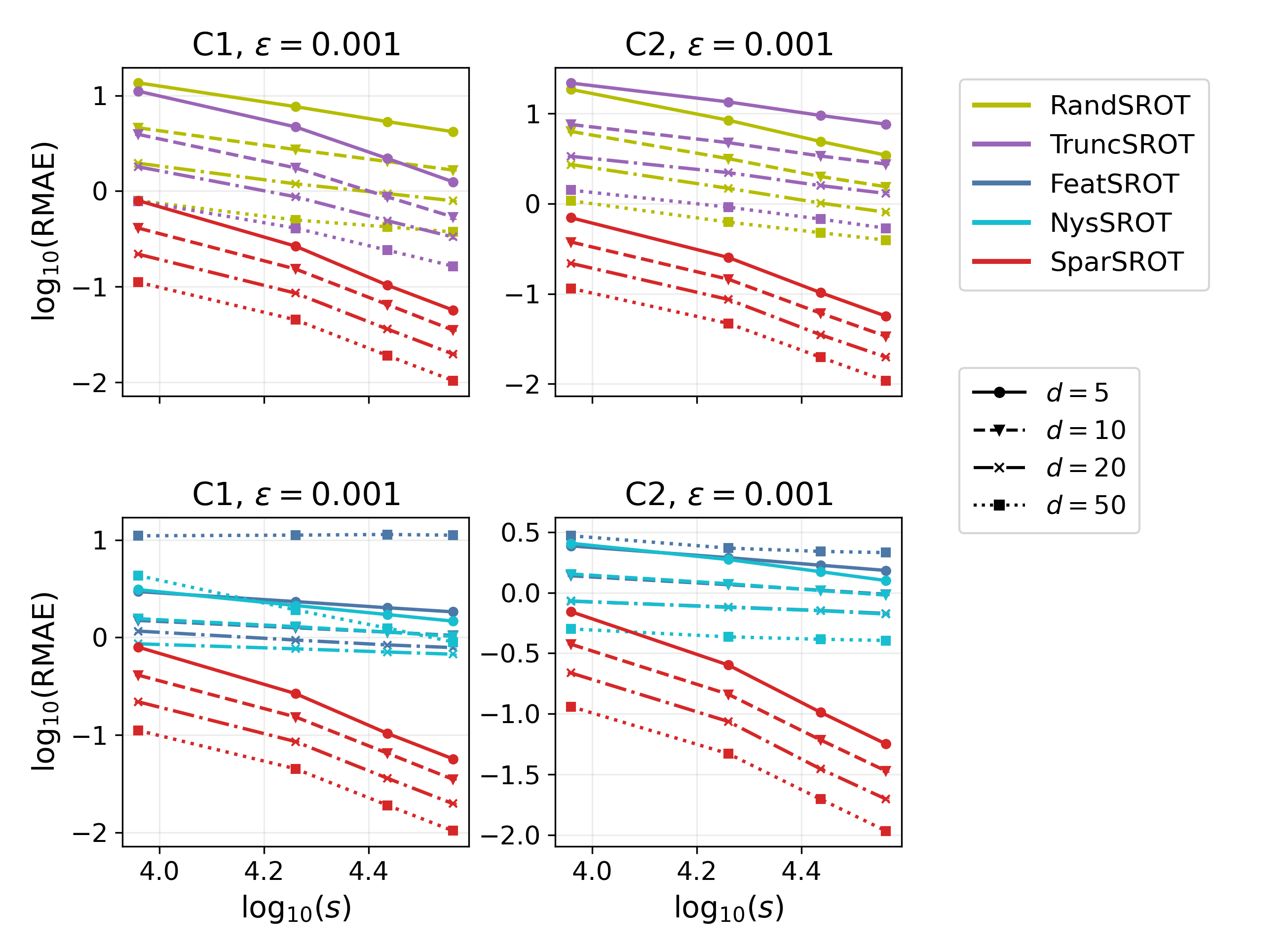}
\caption{RMAE versus the sparse support budget \(s\) with $\eps = 0.001$ under settings $C1$ and $C2$.
All configurations match those in Figure~2.}
\label{fig:RMAE1}
\end{figure}

Figure~\ref{fig:RMAE1} shows that \textsc{SparSROT} remains accurate in this more challenging regime, whereas the low-rank methods \texttt{NysSROT} and \texttt{FeatSROT} deteriorate to performance comparable to \texttt{RandSROT}.
When \(\eps=0.001\), the kernel $\K$ becomes highly localized and is better viewed as approximately sparse rather than globally low rank.

We additionally compare \textsc{SparSROT} with two strong baselines adapted from \citet{gasteiger2021scalable}: \texttt{LSH-SROT} and \texttt{LCN-SROT}.
\texttt{LSH-SROT} uses locality-sensitive hashing to construct a sparse kernel from nearby sample pairs, whereas \texttt{LCN-SROT} corrects a global Nystr\"om approximation with exact kernel values on selected local pairs.
For both methods, the data and tuning parameters determine how many local pairs are retained, making it difficult to match a prescribed support size.
We carefully tune the parameters to make their budgets comparable and match the rank of \texttt{LCN-SROT} to that of \texttt{NysSROT}.
As presented in Figure~\ref{fig:RMAE_LSH}, \textsc{SparSROT} achieves lower RMAE than both baselines in the simulations.
A detailed runtime comparison can be found in the Color Transfer section.

\subsection{Runtime Results}
The following Figure~\ref{fig:CPU_time1} shows the runtime comparison in the small-regularization regime \(\eps=0.001\), where Sinkhorn iterations typically require more steps to converge.
Under the same computational budget, \textsc{SparSROT} achieves the lowest runtime across all baselines.
The advantage increases with \(n\), indicating the efficiency of sparse SROT-aware kernel actions for large-scale problems with small \(\eps\).

\begin{figure}[H]
\centering
\includegraphics[width=0.9\columnwidth]{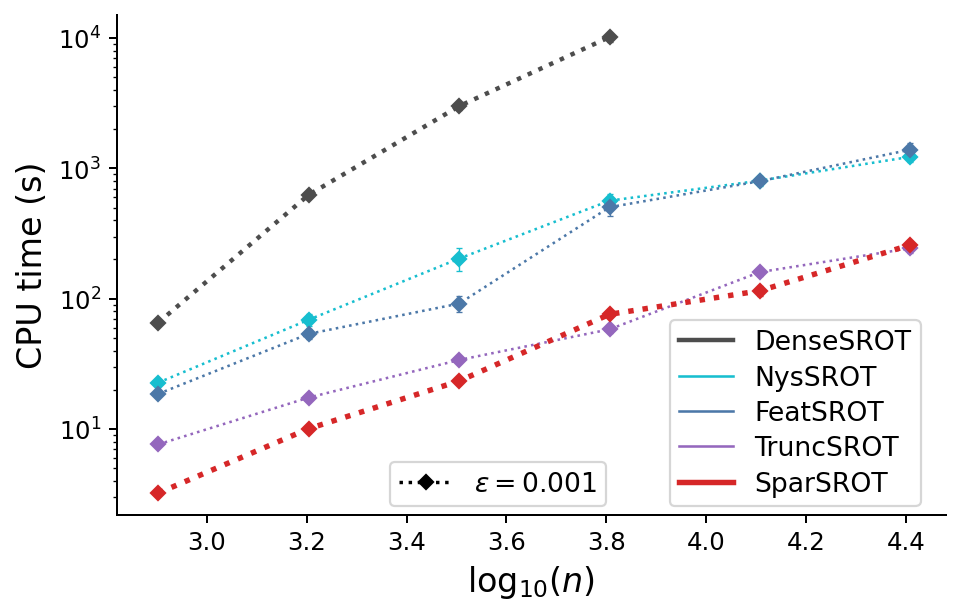}
\caption{CPU runtime in seconds versus the sample size $n$ with \(\eps=0.001\).
All configurations match those in Figure~3.}
\label{fig:CPU_time1}
\end{figure}

\subsection{Generative Model}
Algorithm~\ref{alg:sinkhorn-ae} summarizes the overall training procedure, where the latent-space regularizer $\mathcal{D}(p_Z,f_{\#}p_X)$ can be chosen as either of the following divergences:
\begin{itemize}
    \item Sinkhorn divergence
    \begin{equation*}
    \begin{aligned}
        \operatorname{SD}_\eps(p_Z,&f_{\#}p_X) 
        = \operatorname{OT}_\eps(p_Z,f_{\#}p_X) \\
        &- \frac{1}{2} 
        \operatorname{OT}_\eps(p_Z,p_Z)
        - \frac{1}{2} \operatorname{OT}_\eps(f_{\#}p_X,f_{\#}p_X);
    \end{aligned}
    \end{equation*}
    \item Debiased SROT divergence 
    \begin{equation*}
    \begin{aligned}
        \operatorname{SRD}&_\eps(p_Z,f_{\#}p_X)=
        \operatorname{SROT}_\eps(p_Z,f_{\#}p_X)\\
        &- \frac{1}{2} 
        \operatorname{SROT}_\eps (p_Z,p_Z)
        - \frac{1}{2} \operatorname{SROT}_\eps (f_{\#}p_X,f_{\#}p_X).
    \end{aligned}
    \end{equation*}
\end{itemize}

\begin{algorithm}[t]
\caption{Sinkhorn-type AE training}
\label{alg:sinkhorn-ae}
\begin{algorithmic}[1]
    \STATE \textbf{Input:} training set $\mathcal S_{\rm train}$; prior $p_Z$; encoder $f_{\boldsymbol \theta}$, decoder $g_\theta$;
    epochs $E$; batch size $N$; $\gamma$
    \STATE \textbf{Initialize:} encoder and decoder parameters $\theta$
    \FOR{$e=1,\ldots,E$}
        \FOR{each mini-batch $\{\xvec_i\}_{i=1}^{N} \subset \mathcal S_{\rm train}$}
            \STATE Draw prior samples
            $\{\boldsymbol\zeta_i\}_{i=1}^N
            \overset{\mathrm{i.i.d.}}{\sim}p_Z$
            \STATE Encode $\zvec_i \gets f_\theta(\xvec_i)$ and reconstruct
            $\widehat{\xvec}_i \gets g_\theta(\zvec_i)$
            \STATE Construct the empirical prior $\widehat p_Z = \frac{1}{N} \sum_{i=1}^{N} \delta_{\boldsymbol\zeta_i}$, and the encoded distribution $\widehat q_\theta 
            = \frac{1}{N} \sum_{i=1}^{N}\delta_{\zvec_i}$
            \STATE Compute
            $\displaystyle
            \mathcal L \gets
            \frac{1}{N}\sum_{i=1}^{N}
            c(\xvec_i,\widehat{\xvec}_i)
            + \gamma\,\mathcal{D}(\widehat p_Z,\widehat q_\theta )$
            \STATE Update $\theta$ using Adam with gradient $\nabla_{\theta}\mathcal L$
        \ENDFOR
    \ENDFOR
    \STATE \textbf{Output:} trained encoder $f_\theta$ and decoder $g_\theta$
\end{algorithmic}
\end{algorithm}

\begin{figure}[ht]
    \centering
    \begin{subfigure}[c]{0.22\textwidth}
        \centering
        \includegraphics[width=\linewidth]{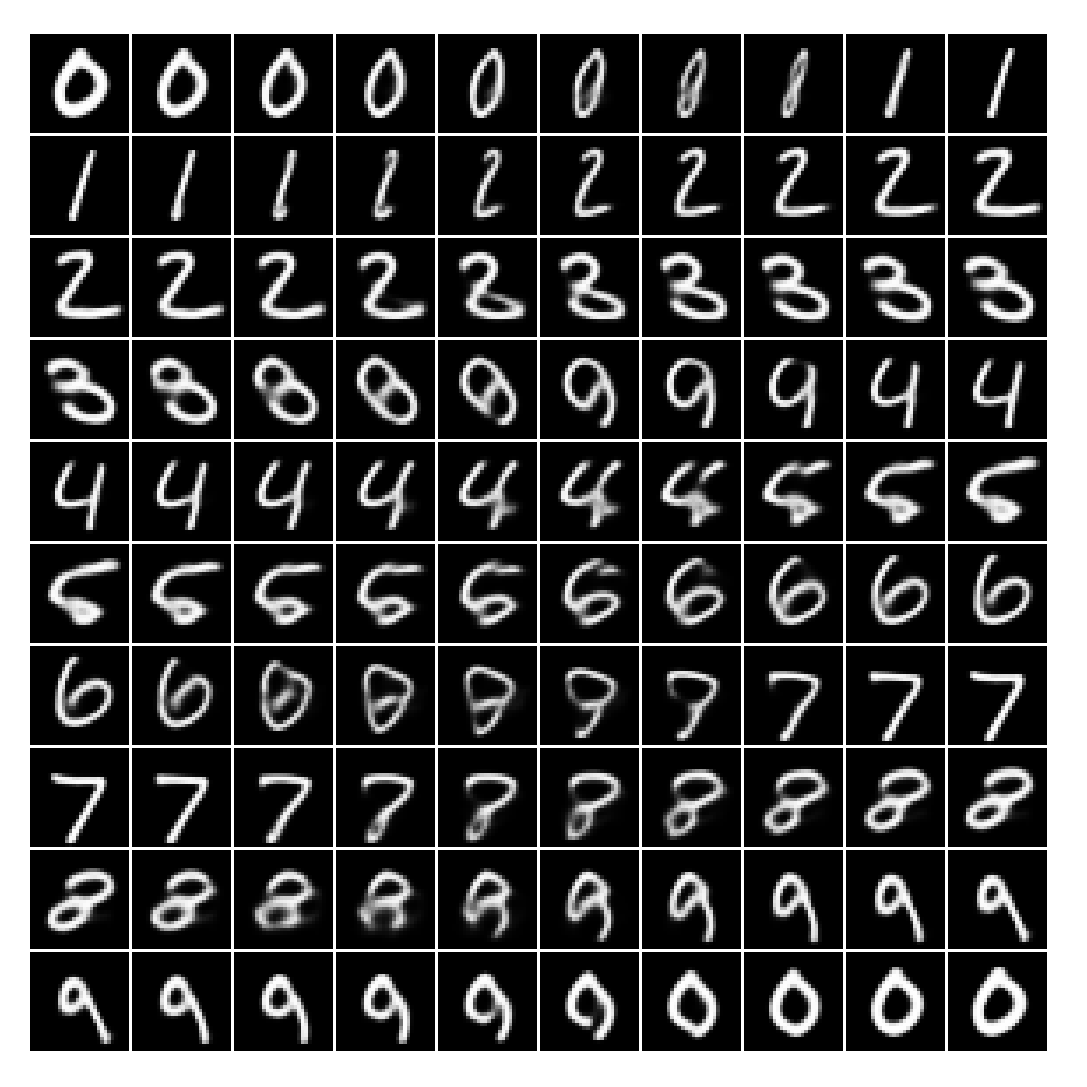}
        \caption{Digit interpolation.}
        \label{fig:interpolation}
    \end{subfigure}
    \hspace{0\textwidth}
    \begin{subfigure}[c]{0.22\textwidth}
        \centering
        \includegraphics[width=\linewidth]{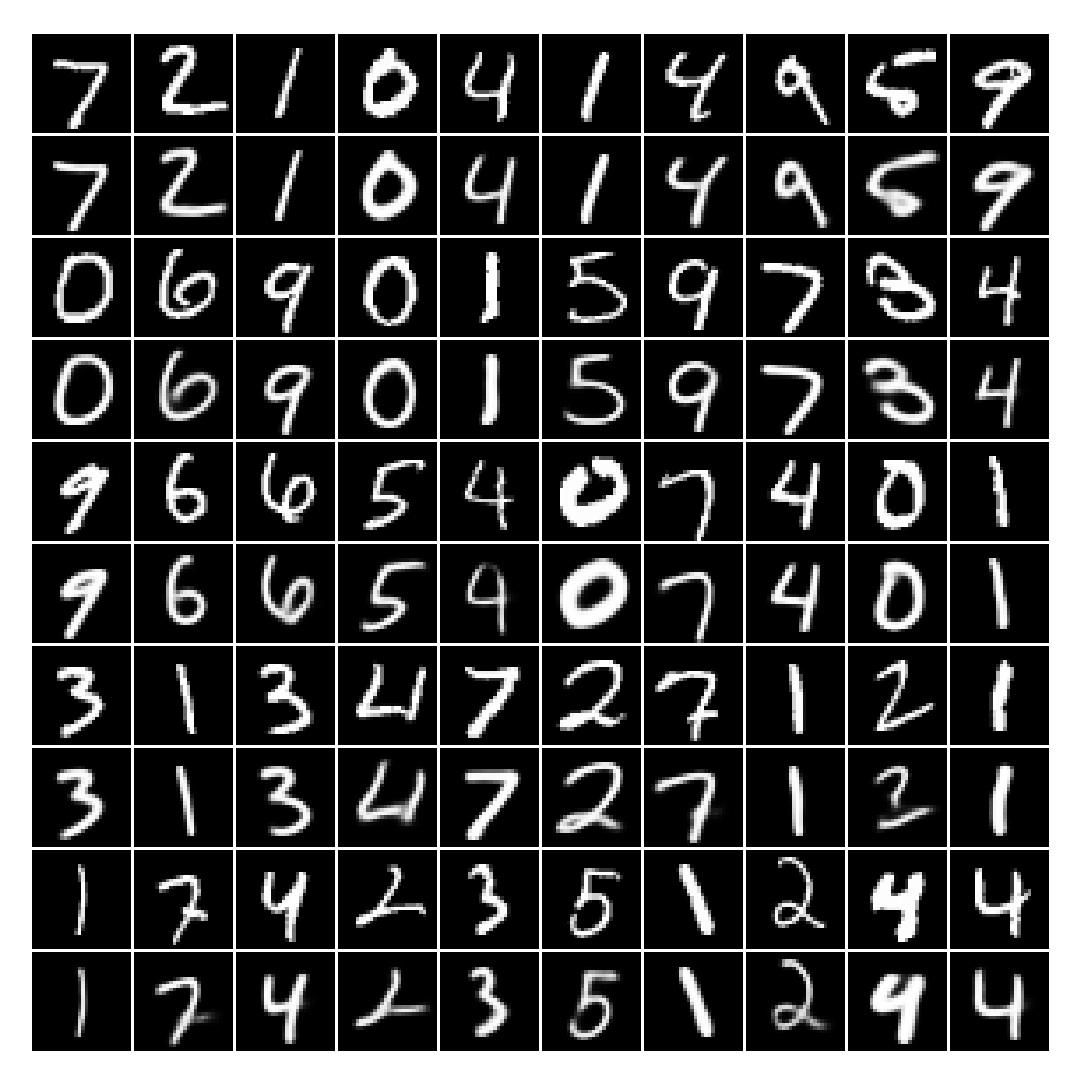}
        \caption{Digit reconstruction.}
        \label{fig:reconstruction}
    \end{subfigure}
    \caption{Visualization results of \textsc{SparSROT}\texttt{-AE} on MNIST.
    (a) Digit interpolations in the learned latent space.
    (b) Digit reconstructions, where odd rows show the original MNIST images and the following even rows show their corresponding reconstructions.}
    \label{fig:ae_visualization}
\end{figure}

We train all methods with Adam using the same hyperparameters, including learning rate $10^{-3}$, batch size $N=1000$, regularization weight $\gamma=0.5$, $\eps=0.001$, and $\lambda=0.01$.
We fix the support budget of \textsc{SparSROT} at $s=8s_0(N)$.
The latent transport cost $\C$ in $\mathcal{D}$ is the Euclidean distance, and reconstruction loss $c$ combines binary cross entropy with an $\ell_1$ reconstruction loss.
Our reported FID metric uses the same Fréchet distance between real and generated feature distributions, but computes the features using a 64-dimensional MNIST classifier embedding instead of the traditional 2048-dimensional ImageNet Inception-v3 representation.
The interpolation and latent reconstruction visualization results of \textsc{SparSROT} are provided in Figure~\ref{fig:ae_visualization}.

\subsection{Open-Vocabulary Multi-Label Classification}

\paragraph{Experiment settings.}
We use frozen CLIP ViT-B/16 features with $n_\ell=8$ curated prompts and embedding dimension $d=512$.
We evaluate all $K=4{,}952$ images from the official VOC 2007 test split over $L=20$ classes \citep{everingham2010pascal} and all $K=40{,}137$ images from the official COCO 2014 evaluation split over $L=80$ classes \citep{lin2014microsoft}.
For an image of size $H_k\times W_k$, ViT-B/16 produces
$m_k=\lceil H_k/16\rceil\lceil W_k/16\rceil$ patch embeddings, so
$m_k$ varies across images.
We set $\eps=0.001$, $\lambda=0.01$, the maximum iteration count to $1{,}000$, and the stopping tolerance to $10^{-6}$.
For each class-image pair, we set the sparse sampling budget to $s^{(\ell,k)}=s_0(\max\{n_\ell,m_k\})$.
For each class $\ell$, we rank all evaluation images in descending order of $S_{k\ell}$ and compute the class-wise average precision $\mathrm{AP}_\ell$ from the corresponding binary ground-truth labels.
We report $\mathrm{mAP}=L^{-1}\sum_{\ell=1}^{L}\mathrm{AP}_\ell$.

\paragraph{Scaling to a large category pool.}
% 解释图片、caption和category和prompt的关系
% caption是每张图片自然含有的
The preceding per-image transport problems are relatively small.
We therefore evaluate solver scalability separately on a large, category-conditioned COCO pool.
From COCO 2014, we select $n=2{,}048$ filtered cat captions and pool $m=215{,}354$ patch tokens from $200$ cat images. 
Let
$\mathbf Q_{\mathrm{cat}}
=(\boldsymbol q_1,\ldots,\boldsymbol q_n)^\top\in\RR^{n\times d}$
denote the normalized caption embeddings and
$\mathbf X_{\mathrm{cat}}
=(\xvec_1,\ldots,\xvec_m)^\top\in\RR^{m\times d}$
the normalized patch embeddings with $d=512$. 
We construct the caption-patch cost matrix
$C_{ij}=1-\operatorname{cos}(\boldsymbol q_i,\xvec_j)$.
Using uniform marginals $\a=\mathbf 1/n$ and $\b=\mathbf 1/m$ and the kernel
$\K=\exp(-\C/\eps)$, we solve
$\operatorname{SROT}_{\eps}(\a,\b;\K)$.
The hard caption marginal preserves every description, whereas the relaxed patch marginal concentrates transport mass on caption-relevant regions and downweights unrelated objects and background. 
This formulation extends the image-level many-to-many matching task in \citet{wudata} to patch-level alignment between natural-language descriptions and visual features.
The resulting coupling induces soft caption--patch correspondences without region-level text annotations.

All hyperparameters and the feature-extraction pipeline follow the preceding experiment. 
This caption--patch pool serves solely as a large-scale, real-world stress test of \textsc{SparSROT}.
Evaluating the induced soft correspondences on downstream classification and grounding tasks is left for future work.
We adopt the same approximation baselines as in the synthetic experiments and evaluate all sparse methods under identical settings with a support budget of $s=4\max\{n,m\}$.
We run dense SROT once as a deterministic reference, requiring $4{,}462.23$ seconds of CPU time and $17.78$ GiB of peak memory.
As shown in Table~\ref{tab:vlm_compact_pool}, \textsc{SparSROT} approximates the dense SROT scalar with the smallest $\operatorname{RMAE}$ while achieving an $85.19\times$ CPU speedup and reducing peak memory by $55.53\%$.
These results demonstrate a favorable balance among approximation accuracy, runtime, and memory efficiency.
% Here \texttt{Rand-SROT} uses uniform sampling over the entries of $\K$ and follows the same procedure as \textsc{SparSROT}, except for its sampling probabilities.

\begin{table}[t]
  \centering
  \small
  \setlength{\tabcolsep}{3.5pt}
  \begin{tabular}{lccc}
    \toprule
    Method & $\operatorname{RMAE}$ & CPU speedup & Mem. reduction \\
    \midrule
    \textsc{SparSROT} & \textbf{1.139} & \textbf{85.19}$\times$ & \textbf{55.53} \\
    % \texttt{Rand-SROT} & 24.84 & \textbf{87.72}$\times$ & \textbf{57.06} \\
    \texttt{TruncSROT} & 11.57 & $74.69\times$ & 54.91 \\
    $\texttt{NysSROT}_{r=3}$ & 98.59 & $29.30\times$ & 48.08 \\
    $\texttt{NysSROT}_{r=200}$ & 19.52 & $6.52\times$ & 48.06\\
    $\texttt{FeatSROT}_{r=3}$ & 17.34 & $50.42\times$ & 45.78 \\
    $\texttt{FeatSROT}_{r=200}$ & 16.35 & $1.46\times$ & 42.18 \\
    \bottomrule
  \end{tabular}
\caption{Scalability on the COCO category pool.
RMAE, end-to-end CPU-time speedup, and peak-memory reduction are measured relative to dense SROT.
RMAE and memory reduction are reported in percent.}
\label{tab:vlm_compact_pool}
\end{table}

\subsection{Color Transfer}
\label{subsec:color}
We use color transfer to assess how closely the transport plan obtained with \textsc{SparSROT} reproduces the color map induced by dense SROT.
Color transfer is naturally asymmetric: every source color must be mapped, but the reference palette need not determine the proportions of colors in the output \citep{rabin2014adaptive,fukunaga2022block,le2021robust}.
We therefore enforce the source marginal and relax the reference marginal.

\begin{table*}[t]
\centering
\small
\setlength{\tabcolsep}{3pt}
\caption{Mean color-transfer errors relative to \textsc{DenseSROT} across
60 DPST image pairs ($\lambda=0.1$, $\eps\in\{0.01,0.001\}$).
For each pair, we compute RMSE and SW$_2$ relative to \textsc{DenseSROT}.
The reported CPU time is the mean end-to-end time per pair, including matrix preprocessing, Sinkhorn iterations, and color mapping. All methods share a comparable sampling budget.}
\begin{tabular}{c ccc ccc}
\toprule
Method& $\text{RMSE}_{\eps=0.01}\downarrow$& ${\text{SW}_2}_{\eps=0.01}\downarrow$& Time$_{\eps=0.01}$ (s)& $\text{RMSE}_{\eps=0.001}\downarrow$ & ${\text{SW}_2}_{\eps=0.001}\downarrow$& Time$_{\eps=0.001}$ (s) \\
\midrule
\textsc{DenseSROT}&-&-&61.12&-&-&505.32 \\
\textsc{SparSROT}& \textbf{0.0362} & \textbf{0.0035} & 4.61 & \textbf{0.0463} & \textbf{0.0045} & 7.12 \\
\texttt{RandSROT}& 0.1291 & 0.0387 & 5.45 & 0.0830 & 0.0130 & 7.92 \\
\texttt{TruncSROT}& 0.3860 & 0.1210 & \textbf{4.41} & 0.1644 & 0.0607 & \textbf{6.85} \\
\texttt{NysSROT} & 0.3079 & 0.1691 & 4.57 & 0.3300 & 0.1346 & 18.64 \\
\texttt{FeatSROT} & 0.2248 & 0.1241 & 4.72 & 0.1909 & 0.0857 & 20.30 \\
\texttt{LSH-SROT}& 0.1666 & 0.0914 & 40.57 & 0.1334 & 0.0686 & 60.77 \\
\texttt{LCN-SROT}& 0.1701 & 0.0904 & 96.10 & 0.1078 & 0.0418 & 140.78 \\
\bottomrule
\end{tabular}
\label{tab:color-transfer}
\end{table*}

\begin{figure}[t]
    \centering
    \begin{subfigure}{\linewidth}
        \centering
        \includegraphics[width=\linewidth]{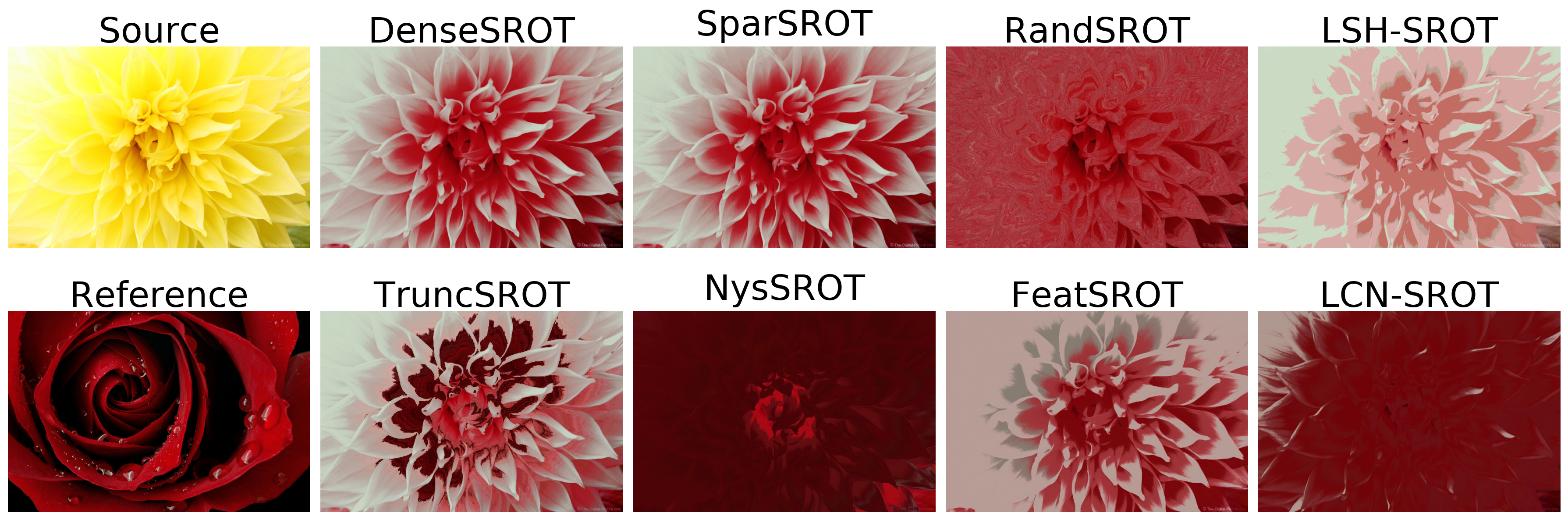}
        \caption{Color-transfer outputs for one DPST image pair. All methods transfer the reference palette to the same source image.}
        \label{fig:color_transfer_images}
    \end{subfigure}
    \par\medskip
    \begin{subfigure}{\linewidth}
        \centering
        \includegraphics[width=\linewidth]{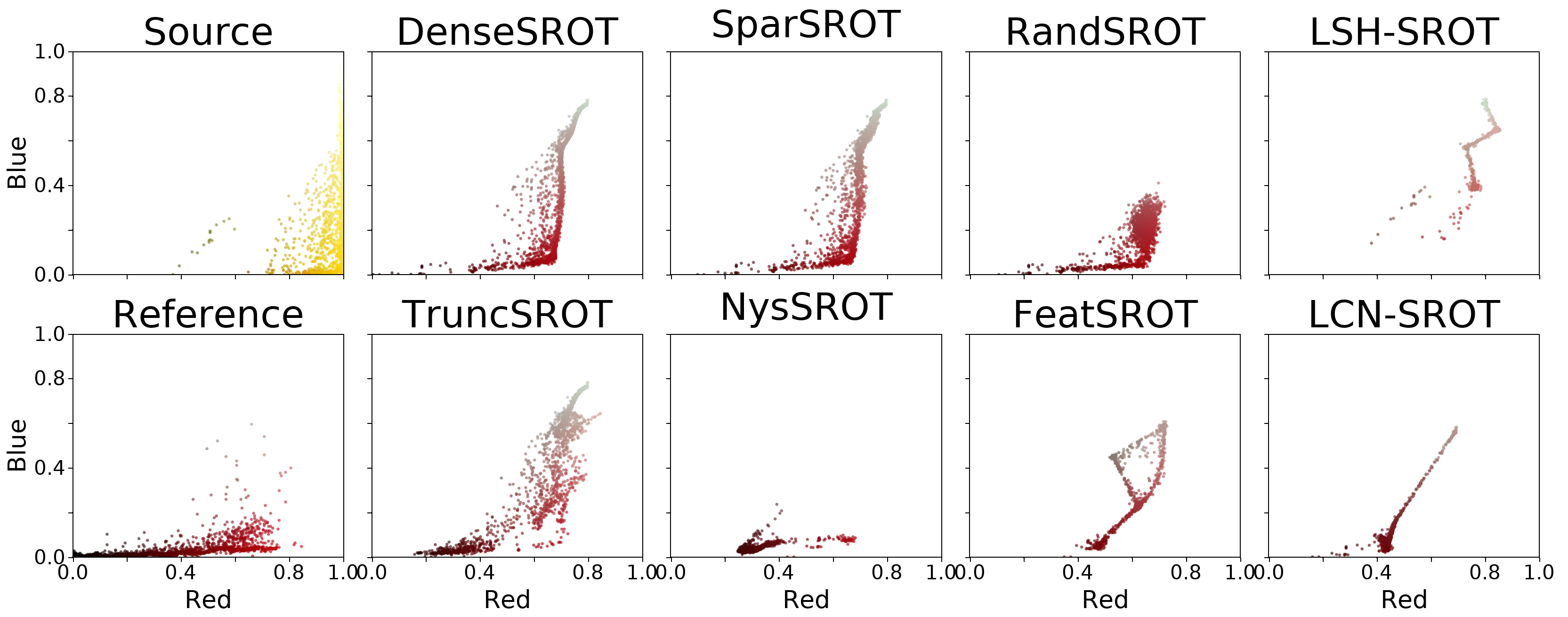}
        \caption{Red--blue projections of RGB samples from the source, reference, and final transferred images of each method.}
        \label{fig:color_transfer_distributions}
    \end{subfigure}
    \caption{Qualitative comparison of color-transfer methods on DPST with $\lam=0.1,\eps=0.01$.}
    \label{fig:color_transfer}
\end{figure}

For each of the 60 image pairs in the Deep Photo Style Transfer (DPST) dataset \citep{luan2017deep}, we transfer the reference palette to the source image, as depicted in Figure~\ref{fig:color_transfer_images}.
Following \citet{ferradans2014regularized} and \citet{le2021robust}, we sample $N=5000$ pixels with replacement from each image. 
We represent the sampled source and reference colors by $\{\xvec_i\}_{i=1}^N$ and $\{\yvec_j\}_{j=1}^N$ in $\mathbb R^3$, respectively, and assign uniform weights $\a$ and $\b$.
We use the squared Euclidean cost $C_{ij}=\|\xvec_i-\yvec_j\|_2^2$ in RGB space.
From the resulting transport plan, we compute a color shift for each sampled source pixel. 
To recolor the full source image, we add to each pixel a weighted average of the shifts of its 16 nearest sampled source pixels in RGB space \citep{ferradans2014regularized,lisparsink}.

We evaluate each approximate plan against the dense SROT plan using two criteria. 
First, we measure pointwise deviations between their barycentric color maps on the sampled source pixels using the root mean squared error (RMSE)
\begin{equation*}
    \operatorname{RMSE}=\sqrt{\frac{1}{N} \sum_{i=1}^N \|\operatorname{Color}_i(\tT)-\operatorname{Color}_i(\T)\|_2^2},
\end{equation*}
where $\T$ is the dense SROT plan, $\tT$ is the plan obtained with the surrogate kernel, and $\operatorname{Color}_i(\T)=\sum_{j=1}^N T_{ij}\yvec_j/a_i$ is the barycentric color assigned to $\xvec_i$.
Second, we compute the sliced Wasserstein-2 distance (SW$_2$) between the RGB distributions of the two full output images after interpolation.
Thus, RMSE measures agreement at individual sampled pixels, whereas SW$_2$ measures agreement between the output palettes as a whole.
We fix $\lambda=0.1$ and evaluate both $\eps=0.01$ and $\eps=0.001$.
We set the sparse sampling budget to $s=8s_0(N)$ and compare accelerated methods under comparable computational budgets.

At both regularization levels, \textsc{SparSROT} achieves the lowest mean RMSE and SW$_2$ among the approximations, as presented in Table~\ref{tab:color-transfer}. 
It illustrates that \textsc{SparSROT} best preserves dense SROT plans under these metrics while substantially reducing end-to-end CPU time.
\texttt{LSH-SROT} and \texttt{LCN-SROT} take longer than \textsc{SparSROT} due to their higher preprocessing costs.
Figure~\ref{fig:color_transfer_images} compares the recolored images for one DPST pair. 
For this pair, the red--blue projection of the \textsc{SparSROT} output most closely resembles that of \textsc{DenseSROT} (Figure~\ref{fig:color_transfer_distributions}), consistent with the quantitative comparison.

\end{document}